\documentclass{article}

\usepackage[final,main]{neurips_2026}

\usepackage[utf8]{inputenc}
\usepackage[T1]{fontenc}
\usepackage{hyperref}
\usepackage{url}
\usepackage{booktabs}
\usepackage{tabularx}
\usepackage{dcolumn}
\usepackage{amsfonts}
\usepackage{nicefrac}
\usepackage{microtype}
\usepackage{xcolor}

\usepackage{graphicx}
\usepackage{subcaption}
\usepackage{amsmath}
\usepackage{amssymb}
\usepackage{mathtools}
\usepackage{amsthm}
\usepackage{enumitem}
\usepackage{wrapfig}
\usepackage{algorithm}
\usepackage{algorithmic}

\usepackage{xspace}
\newcommand{\mup}{$\mu$P\xspace}

\usepackage{tikz}
\usetikzlibrary{positioning, fit, calc, arrows.meta, backgrounds}

\definecolor{cD}{RGB}{32,99,193}
\definecolor{cL}{RGB}{220,110,30}
\definecolor{cK}{RGB}{50,150,80}
\definecolor{cB}{RGB}{150,60,180}
\definecolor{cT}{RGB}{150,60,180}
\definecolor{cMark}{RGB}{220,30,120}

\usepackage[capitalize,noabbrev]{cleveref}

\theoremstyle{plain}

\theoremstyle{definition}

\theoremstyle{remark}

\title{Scaling General Architectures and Optimizers with Automatic Parameterization}

\author{%
  Shikai Qiu$^{1}$\hspace{0.35em}Martin Marek$^{1}$\hspace{0.35em}Zixi Chen$^{1}$\hspace{0.35em}Andres Potapczynski$^{1}$\hspace{0.35em}Andrew Gordon Wilson$^{1,2}$ \\
  $^{1}$New York University \hspace{1.5em} $^{2}$Perplexity AI
}

\usepackage{float}
\begin{document}

\maketitle

\begin{abstract}
How should the initialization, learning rate, and other hyperparameters of a neural network scale with its width, depth, context length, or batch size? Existing answers have each been derived for a specific architecture, optimizer, and scaling axis, as in \mup\ for width, Depth-\mup\ and CompleteP for depth, and SDE models of stochastic gradient training for batch size. We show that these rules follow from a single principle: as the scaled sizes grow, the training program should approach a limit that is still the same program. Concretely, we require \emph{maximal balance}, i.e., that no contribution to the input of a nonlinear instruction, whether from the initial weights, their updates, or constants such as Adam's $\epsilon$, becomes negligible in the limit, a single condition that also ensures stability. Since the principle is a statement about the instructions of a program, and every size enters a program through sums that grow either coherently or incoherently, it can be applied to any training program automatically. We develop \emph{automatic parameterization} (AutoP)\renewcommand{\thefootnote}{$\dagger$}\footnote{Code available at \url{https://github.com/shikaiqiu/automatic-parameterization}.}\setcounter{footnote}{0}\renewcommand{\thefootnote}{\arabic{footnote}}, a general formulation that turns the principle into inequalities on the exponents of all hyperparameters and solves them. AutoP recovers \mup, the depth scalings, and the SDE batch-size rules across architectures and optimizers. It also finds rules that transfer hyperparameters in settings without an accepted scaling rule, such as a learning rate that is linear in the batch size for Lion and decays as the inverse square root of the width for Hyperball. Applied without modification to all 35 Flax model families in the HuggingFace Transformers library, AutoP finds a unique scaling rule for each, under which the optimal learning rate transfers across widths for all twelve families we train, including GPT-2, LLaMA, and BERT. Its rules also transfer the optimal learning rate for seventeen optimizers, including Lion, Shampoo, and NorMuon. Much as automatic differentiation replaced the error-prone derivation of gradients, AutoP replaces the error-prone derivation and implementation of scaling rules, letting practitioners scale up new architectures and optimizers directly from their training code.

\end{abstract}

\section{Introduction}

\begin{figure*}[t]
\centering
\includegraphics[width=\textwidth]{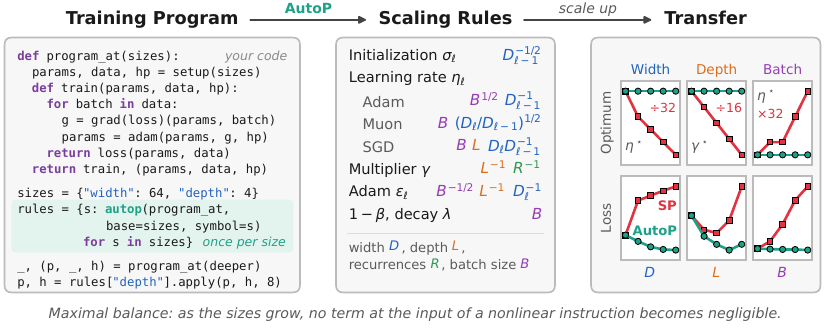}
\caption{\small\textbf{AutoP derives how all hyperparameters scale from a single principle: as the scaled sizes grow, the training program should approach a limit that is still the same program, where no part of it, such as the initial weights, their updates, or Adam's $\epsilon$, becomes negligible.} (\textbf{Left}) The user writes a function that builds the training program at given sizes and calls AutoP once per size (\Cref{app:usage}). (\textbf{Middle}) AutoP solves for the exponents that satisfy maximal balance (\Cref{fig:principle}), shown for a residual network of width $\textcolor{cD}{D}$ and depth $\textcolor{cL}{L}$ applied $\textcolor{cK}{R}$ times and trained with batch size $\textcolor{cB}{B}$. The resulting rules include \mup\ for width, CompleteP's branch multiplier for depth, and the batch-size rules derived from SDE models. (\textbf{Right}) Under these rules, a hyperparameter tuned at the smallest size stays close to optimal as the size grows. Under the standard parameterization (SP), the optimum shifts by a factor of up to $32$ and the loss at the largest size is higher than under AutoP. We show the learning rate $\eta$ across the width of a transformer, the branch multiplier $\gamma$ across its depth, and Lion's learning rate across batch size.}
\label{fig:autop}
\vspace{-0.4cm}
\end{figure*}

As neural networks grow ever larger, the rules for how their hyperparameters change with size have become as consequential as the hyperparameters themselves. A learning rate tuned on a small model can destabilize a larger one \citep{yang2021v}, and an optimizer that outperforms its baseline at a small size can lose its advantage at a larger one when the hyperparameters are scaled incorrectly \citep{liu2025muon, qiu2025hyperparameter}. A line of theoretical work has answered how hyperparameters should scale in specific settings, prescribing \mup\ for width \citep{yang2021infty, yang2021v}, Depth-\mup\ and CompleteP for depth \citep{bordelon2023depthwise, yang2023feature, dey2025don}, linear and square-root learning-rate rules for batch size \citep{goyal2017accurate, malladi2022sdes}, timescale rules for weight decay \citep{wang2024set, bergsma2025power}, and tailored prescriptions for matrix-preconditioned optimizers \citep{liu2025muon, pethick2025training}.

However, each of these rules follows from a careful analysis of one architecture, one optimizer, and one scaling axis, and this case-by-case approach struggles to keep pace with how quickly new architectures and optimizers appear. A new optimizer or architectural component calls for a new analysis along each axis and of its interactions with existing components. Even well-studied settings have seen their prescriptions revised, as with the $1/d_\mathrm{head}$ scaling of attention logits \citep{yang2021v} and the depth scalings of Depth-\mup\ and CompleteP. The derivation of scaling rules has thus become a bottleneck for scaling up new ideas.

In this work, we show that these rules are instances of a single principle that applies to any training program. The principle is that as the scaled sizes grow, whether the width, depth, context length, or batch size, the training program should approach a limit that is still the same program. Between two nonlinear instructions, a program only adds and multiplies values, so the input of a nonlinear instruction is a sum of terms, such as the contributions $W_0 h$ and $\Delta W h$ from the initial weights of a layer and from their update. The limit remains the same program when no term becomes negligible at the input of a nonlinear instruction. We refer to this requirement as \emph{maximal balance} and show that it ensures stability and determines how all hyperparameters must scale. It recovers \mup, the depth scalings, and the batch-size rules derived from SDE models of stochastic gradient training as special cases (\Cref{fig:autop}).

The principle applies to any program because it is a statement about the program's instructions, and checking it only requires knowing how the values in the program scale. Growing sizes enter a program through sums, over the neurons of a layer, the layers of a network, the positions of a sequence, the examples of a batch, or the steps of training. A sum grows linearly or as the square root of its length, depending on whether its terms add coherently or incoherently. Tensor Programs \citep{yang2021infty, yang2023iv} determine which case applies for width, and similar arguments apply to the other axes. Building on this observation, we develop \emph{automatic parameterization} (AutoP), a general formulation of parameterization that infers how the values in a training program scale and turns the principle into inequalities on the exponents of all hyperparameters. Much as automatic differentiation applies the chain rule to any program instruction by instruction, AutoP applies the principle to any training program, letting researchers scale up a new architecture or optimizer without rederiving how its hyperparameters should scale.

We summarize our main contributions as follows:
\begin{enumerate}
    \item We identify a single principle behind hyperparameter scaling rules, that the limit of a training program should be the same program, and show that the single condition it imposes, maximal balance, fixes how hyperparameters scale (\Cref{sec:method:principle}).
    \item We develop AutoP, which infers how the values in a training program scale and solves the resulting constraints for the exponents of its hyperparameters (\Cref{sec:method}, \Cref{app:implementation}).
    \item We show that AutoP recovers \mup\ across architectures and optimizers, Depth-\mup\ and CompleteP for depth, and the batch-size rules derived from SDE models. It also recovers the known rules on thousands of randomly generated training programs. Applied without modification to the $35$ Flax model families in the HuggingFace Transformers library and to seventeen optimizers, it finds rules that transfer the optimal learning rate across widths in all cases we train (\Cref{sec:method:examples}, \Cref{sec:experiments}, \Cref{app:suite}).
    \item In settings without an accepted scaling rule, such as the batch size under Lion and the width under Hyperball, we show that AutoP finds rules that transfer hyperparameters along each axis (\Cref{sec:exp:opt,sec:exp:loops,sec:exp:batch}, \Cref{app:new-rules,app:exp-details}).
\end{enumerate}

\section{Background}

\paragraph{Width and Depth.}
The Maximal-Update Parameterization (\mup) \citep{yang2021infty, yang2023iv, yang2021v} prescribes how the initialization, learning rate, and other hyperparameters of each layer should scale with the width $D$ for training to stay stable while each layer keeps learning features as $D \to \infty$, e.g., $\eta \propto 1/D$ for a hidden layer trained with Adam \citep{kingma2015adam}. Under \mup, hyperparameters tuned on a small model transfer to models that are orders of magnitude wider \citep{yang2021v}. Its rules include corrections specific to an architecture, such as the $1/d_\mathrm{head}$ scaling of attention logits in the head dimension $d_\mathrm{head}$ \citep{yang2021v}. Later work extends them to matrix-preconditioned optimizers \citep{ishikawa2023parameterization, pethick2025training, shah2025practical, qiu2025hyperparameter}, such as Shampoo \citep{gupta2018shampoo}, SOAP \citep{vyas2024soap}, and Muon \citep{jordan2024muon}, and formulates them through the spectral norms of the weights and their updates \citep{yang2023spectral, large2024scalable, bernstein2024old, pethick2025training}. For residual networks, multiplying the output of each residual block by $\gamma \propto L^{-\alpha}$ with $\alpha \in [1/2, 1]$ keeps the updates of the features stable as the depth $L$ grows \citep{bordelon2024infinite, dey2025don}. Depth-\mup\ uses $\alpha = 1/2$ \citep{bordelon2023depthwise, yang2023feature}, while CompleteP \citep{dey2025don} uses $\alpha = 1$ to achieve non-lazy learning in all layers.

\paragraph{Batch Size and Weight Decay.}
Below the critical batch size \citep{mccandlish2018empirical}, where minibatch noise limits the learning rate, SDE models of training give the linear rule $\eta \propto B$ in the batch size $B$ for stochastic gradient descent (SGD) \citep{jastrzebski2018width, malladi2022sdes}, which \citet{goyal2017accurate} found empirically. For Adam, they give the square-root rule $\eta \propto \sqrt{B}$, with matching rules for $\epsilon$ and the moment rates \citep{malladi2022sdes}. For weight decay, \citet{wang2024set} show that the weights trained by AdamW \citep{loshchilov2017decoupled} are an exponential moving average of recent updates with timescale $1/(\eta\lambda)$ \citep[see also][]{bergsma2025power}. As with width and depth, these prescriptions require a separate derivation for each optimizer, including recent rules that transfer AdamW's hyperparameters jointly across width, depth, batch size, and training horizon \citep{mlodozeniec2026completed}.

\paragraph{Prior Approaches to Automatic Scaling.}
The modular norm \citep{large2024scalable, bernstein2024modular} normalizes updates in a norm built from per-module norms, transferring the learning rate across width and depth. AutoInit \citep{bingham2023autoinit} derives the initialization of an architecture by propagating the means and variances of its signals, and unit scaling \citep{blake2023unit, blake2024umup} gives the weights, activations, and gradients unit variance at initialization. These approaches cover only initialization or learning rates across width and depth and require specifying how each new module scales, whereas AutoP derives all scaling rules from the program.

\section{Automatic Parameterization}
\label{sec:method}

We now state the principle behind AutoP, describe how AutoP infers how the values in a program scale without running it at large sizes, and show how the principle recovers known scaling rules for width, depth, and batch size.

\subsection{Setup}
\label{sec:method:setup}

A training program maps the initial parameters $\theta_0$, the data, and a set $\Omega$ of hyperparameters to the loss $\mathcal L$ of the parameters $\theta_T$ after $T$ steps of training. The hyperparameters $\omega \in \Omega$ include the initialization scale $\sigma$, learning rate $\eta$, and weight decay $\lambda$ of each parameter, Adam's $\epsilon$ and the rates $1-\beta_1$ and $1-\beta_2$ of its moment averages, and multipliers such as the branch multiplier $\gamma$ of a residual network. We let the sizes grow as powers of a single index $n$, e.g., width $D \propto n$, depth $L \propto n$, or the number of steps $T \propto n$ at a fixed number of training tokens, i.e., batch size $B \propto n^{-1}$. We write $|x| \sim n^{s_x}$ when a typical entry of $x$ scales as $n^{s_x}$. A parameterization assigns an exponent to each hyperparameter, $\omega \propto n^{s_\omega}$, and AutoP determines the exponents $s_\Omega = (s_\omega)_{\omega \in \Omega}$, while the prefactors are tuned at a small size. We view the program as a sequence of \emph{instructions}, i.e., the primitive steps of the forward pass, the backward pass produced by automatic differentiation, and the optimizer update. The exponent $s_x$ of any value $x$ in the program is then a function of $s_\Omega$.

\subsection{The Principle: The Limit Is the Same Program}
\label{sec:method:principle}

\begin{figure*}[t]
\centering
\includegraphics[width=\textwidth]{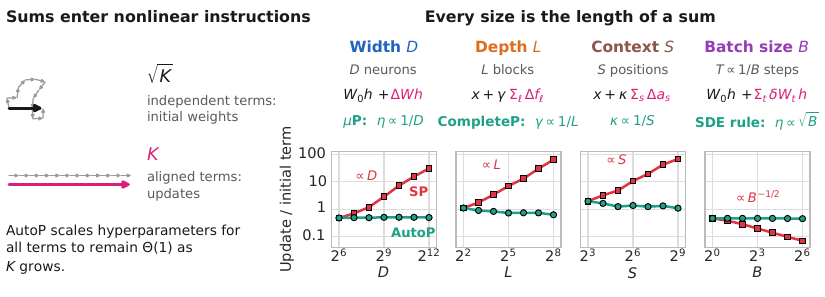}
\caption{\small\textbf{Maximal balance gives a scaling rule along every size, with \mup\ as its instance for width.} (\textbf{Left}) A term at the input of a nonlinear instruction is a sum, which grows as $\sqrt{K}$ when its $K$ summands are independent, as for the initial weights acting on their input, and as $K$ when they are aligned, as for the updates. (\textbf{Right}) A size sets the length of such a sum: in four small programs, the ratio of the update term to the initial term after training grows or decays with the size under SP at the labeled rate. Under the rule found by AutoP, i.e., \mup\ for width, CompleteP for depth, an attention multiplier $\kappa \propto S^{-1}$ for context length $S$, and the SDE rule for batch size, the ratio stays nearly constant.}
\label{fig:principle}
\vspace{-0.3cm}
\end{figure*}

We require that as $n \to \infty$ the training program approaches a limit that is still the same program, i.e., a limit in which each instruction plays the same role as it does at finite size. To make this requirement precise, we note that between two nonlinear instructions a program only adds and multiplies values, so the input of a nonlinear instruction is a sum of \emph{terms}, each of which is a product of factors. A parameter contributes to a term either through its initial value or through its update during training, and the output of an earlier nonlinear instruction contributes as a single factor. A hyperparameter can either multiply a term, as with an initialization scale or a learning rate, or appear as a separate term, as with the $\epsilon$ in Adam's denominator. For example, the pre-activation $W h$ of a hidden layer with weights $W = W_0 + \Delta W$ and input $h$ consists of the two terms $W_0 h$ and $\Delta W h$ (\Cref{fig:principle}), and Adam's denominator $\sqrt{v} + \epsilon$ consists of the terms $\sqrt{v}$ and $\epsilon$. If a term becomes negligible at the input of a nonlinear instruction as $n \to \infty$, it has no effect on the limit, which is then effectively a different program. The principle therefore reduces to a single condition on the inputs of nonlinear instructions.

\paragraph{Maximal Balance.}
We require that every term $t$ in the input $x$ of a nonlinear instruction $\phi$ has the scale $x_\phi$ at which $\phi$ is nonlinear,
\begin{equation}
\label{eq:balance}
|t| \asymp x_\phi \qquad \text{for every term $t$ of the input $x$ of $\phi$},
\end{equation}
where $a \asymp b$ means $s_a = s_b$. We refer to~\eqref{eq:balance} as \emph{maximal balance}, after the principle of maximal balance in asymptotic analysis \citep{kruskal1963asymptotology}. This principle states that the most informative scaling of a problem keeps a maximal set of its terms comparable, with no term neglected without a good reason, as in the method of dominant balance \citep{bender1999advanced}. A transcendental instruction, such as an exponential or a hyperbolic tangent, is nonlinear for inputs of scale $\Theta(1)$, so $x_\phi = 1$. In contrast, a homogeneous instruction, such as a ReLU, a power, a division, or a normalization, has no intrinsic scale, so $x_\phi = |x|$ and~\eqref{eq:balance} only requires the terms of its input to have the same scale. We impose~\eqref{eq:balance} at the steady state of training, i.e., after enough steps for the exponents to stop changing, and we treat the gradient of each objective as a single term regardless of how automatic differentiation computes it. At the pre-activation of a hidden layer, maximal balance requires $\Delta W h \asymp W_0 h$, the maximal-update condition of \citet{yang2021infty}. Maximal balance extends this condition from the updates of hidden layers to all terms of a training program. The neural tangent parameterization violates this condition, since training changes the hidden pre-activations by only a fraction $D^{-1/2}$ of their scale, resulting in the lazy regime \citep{jacot2018neural, chizat2019lazy}. At Adam's denominator, maximal balance requires $\epsilon \asymp \sqrt{v}$, i.e., $\epsilon$ scales like the gradient entries \citep{yang2023iv}. Maximal balance also applies to the exponential $e^{-rT}$ implicitly computed by a recurrence that decays at a rate $r$ over $T$ steps, such as Adam's moment averages ($r = 1-\beta$) or weight decay ($r = \lambda$), where it requires $rT = \Theta(1)$ (\Cref{sec:method:examples}).

\paragraph{Stability Follows.}
Maximal balance also ensures stability, so AutoP imposes no separate stability requirement. A value that diverges with $n$ is eventually added to a term of fixed scale, such as the data, a constant, or the $\Theta(1)$ scale of a transcendental instruction, and this term then becomes negligible, violating maximal balance. For example, if the output of the network diverges, the targets become negligible in a squared loss. A value can diverge without violating maximal balance only along an exact symmetry of the program, which we fix by a convention below. In some programs, no choice of exponents satisfies~\eqref{eq:balance} for all terms. For example, in a residual network without a final normalization, the skip path carries the initial embedding to the readout, and this contribution must vanish in any parameterization that learns features \citep{yang2021infty}. In such cases, AutoP finds the exponents under which no term exceeds its scale and as few terms as possible become negligible, giving priority to terms that involve updates over those that involve only initial weights (\Cref{app:readings}).

\paragraph{Why the Principle Is Stated on the Program.}
Since~\eqref{eq:balance} refers to the instructions inside the program, AutoP is defined on the program rather than on the function from hyperparameters to loss that it computes. This function alone is insufficient, since under both the neural tangent parameterization and \mup\ the loss is finite and depends on all hyperparameters, and the two differ only in the scale of the terms at the hidden activations.

\paragraph{Symmetries.}
The principle cannot distinguish parameterizations related by an exact symmetry of the program, e.g., rescaling a branch multiplier while inversely rescaling the initialization and learning rate of the weights it multiplies. We resolve this ambiguity with a convention that we refer to as the \emph{activation gauge}: with all multipliers such as $\gamma$ set to one, the output of the first instruction that applies a parameter is $\Theta(1)$ at initialization. This convention fixes one parameter per symmetry, in the order in which the program uses the parameters. Up to these symmetries, the principle selects a unique parameterization in nearly all settings we consider, including the depth of residual networks (\Cref{sec:method:examples}). If a program admits a range of exponents, AutoP reports the full range.

\subsection{Inferring How Every Value Scales}
\label{sec:method:scales}

To apply the principle, AutoP needs the exponents of all values in the program and of the terms at the input of each nonlinear instruction as functions of $s_\Omega$, without running the program at large sizes. The key observation is that sizes enter a program through sums (\Cref{fig:principle}), and a sum of $K$ summands with a shared mean and independent fluctuations grows as $\sum_{i=1}^{K} x_i \sim K\, \mathbb E[x] + \sqrt{K}\, \mathrm{sd}(x)$, where $\mathrm{sd}$ is the standard deviation. The sum is coherent when the mean dominates and incoherent when the fluctuations do, and correlated fluctuations also add coherently, so determining which case applies requires tracking the correlations between the summands. For each value in the program, AutoP therefore tracks its scale, the scale of its mean, and the scale of its dependence on each independent source of randomness in the program, and computes the required moments using Wick's theorem.

The sources of randomness depend on the scaling axis, and for width they are the independent Gaussian entries of the initial weight matrices. Tensor Programs \citep{yang2021infty, yang2023iv} provide exact rules for these entries, including the coherent term from a matrix and its transpose in the backward pass. For depth, the weights of different layers are independent, and the sign symmetry of the weights determines which terms have a nonzero mean. For batch size, the examples are sampled independently at each step.

AutoP also tracks the terms that make up each value. A sum takes the union of the terms of its operands, a product multiplies them, and the output of a nonlinear instruction is treated as a single new term (\Cref{app:implementation}). Since these rules combine exponents through sums, maxima, and minima, each exponent $s_x$ is a piecewise-linear function of $s_\Omega$.

\begin{figure*}[t]
\centering
\includegraphics[width=\textwidth]{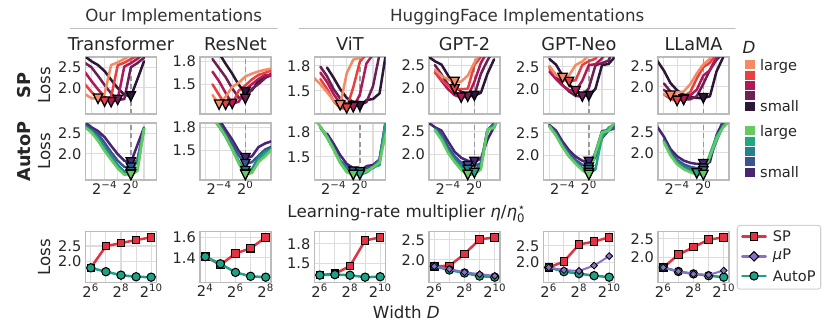}
\caption{\small\textbf{AutoP transfers the learning rate across width for a range of architectures, including unmodified HuggingFace models.} The first two columns train our two-block transformer on character-level text and a ResNet on CIFAR-10 with Adam. The last four train unmodified HuggingFace models, a vision transformer (ViT) on CIFAR-10 and one block of GPT-2, GPT-Neo, and LLaMA on characters. The widths range from $2^6$ to $2^{10}$, and the ResNet has $2^4$ to $2^8$ channels. (\textbf{Top}) Under the standard parameterization (SP), the optimal learning rate shifts as the width grows. (\textbf{Middle}) Under AutoP, the learning rate tuned at the smallest width stays close to optimal. (\textbf{Bottom}) At this base learning rate $\eta_0^\star$ (dashed line), the loss at the largest width is lower than at the smallest width under AutoP and higher under SP. For GPT-2, GPT-Neo, and LLaMA, we also show the standard \mup\ rules on the unmodified code. $\blacktriangledown$ marks the optimum of each curve, and darker curves correspond to smaller sizes. The other figures in \Cref{sec:experiments} follow the same layout and report the validation loss.}
\label{fig:arch}
\vspace{-0.3cm}
\end{figure*}

\subsection{Solving for the Exponents}
\label{sec:method:solve}

Maximal balance then becomes a set of piecewise-linear constraints on $s_\Omega$. Starting from a candidate $s_\Omega$, AutoP evaluates the exponents and their gradients, which define an exact local linear model of the constraints, solves a linear program to find a point that satisfies this model, and repeats until all constraints are satisfied. To determine which array dimensions grow, AutoP traces the program at two values of $n$, so it requires no input beyond the program, its hyperparameters, and the sizes to scale (\Cref{app:implementation}).

\subsection{Walking Through the Principle}
\label{sec:method:examples}

\begin{figure*}[t]
\centering
\includegraphics[width=\textwidth]{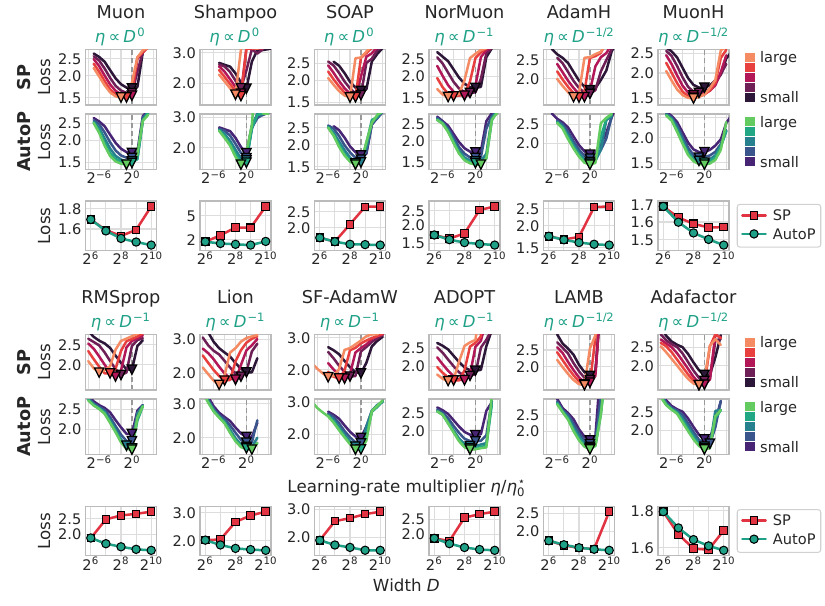}
\caption{\small\textbf{AutoP transfers the learning rate across width for a range of optimizers, with the rule it finds for each.} The columns train the two-block transformer at widths from $2^6$ to $2^{10}$, one optimizer per column, with the learning-rate rule for the hidden matrices shown above. (\textbf{Top}) We train with optimizers that act on entire weight matrices: Muon, Shampoo, SOAP, NorMuon, and Hyperball with Adam (AdamH) and with Muon (MuonH) as the base optimizer. They are applied to the hidden matrices, where both the fan-in and the fan-out grow with $D$, with Adam on the other parameters. (\textbf{Bottom}) We train with the Optax implementations of six further optimizers. Under SP, the loss at the base learning rate degrades as the width grows. Under AutoP, it stays close to the best loss, except for Shampoo at the largest width.}
\label{fig:opt}
\vspace{-0.5cm}
\end{figure*}

\paragraph{Width Recovers \mup.}
Consider a hidden layer of width $D$ trained with Adam, with weights $W = W_0 + \Delta W$ acting on an input $h$ with entries of scale $\Theta(1)$ (\Cref{fig:principle}). The initial weights are independent of $h$, so $|W_0 h| \sim \sigma \sqrt{D}$, while the Adam update has entries of scale $\eta$ that are aligned with $h$, so $|\Delta W h| \sim \eta D$. The gauge sets $\sigma\sqrt{D} \asymp 1$, and maximal balance at the subsequent activation requires $\eta D \asymp 1$, which gives $\sigma \propto D^{-1/2}$ and $\eta \propto D^{-1}$. Applied to all layers, the same reasoning yields \mup\ for SGD, SignSGD \citep{bernstein2018signsgd}, and Adam, and the corresponding per-layer rules for Muon and AdaMuon \citep{si2025adamuon} (\Cref{fig:arch,fig:opt,fig:opt-scale}, \Cref{tab:suite}).

\paragraph{Depth Recovers Depth-\mup\ and CompleteP.}
For a residual network $h_{\ell+1} = h_\ell + \gamma\, f_\ell(h_\ell)$ with $L$ blocks and branch multiplier $\gamma \propto L^{s_\gamma}$, the branches add incoherently across layers at initialization, since each branch is odd in the weights of its layer, and coherently after training aligns their updates. When each block contains a single weight matrix, maximal balance at the normalization of the next block selects $s_\gamma = -\tfrac12$, the exponent of Depth-\mup\ \citep{bordelon2023depthwise, yang2023feature}. For a smaller multiplier, the sum of the initial branches, of scale $\gamma \sqrt{L}$, becomes negligible compared to the sum of their updates, of scale $\Theta(1)$. When each block contains a hidden layer, as in a transformer, all depth scalings with $s_\gamma \in [-1, -\tfrac12]$ and block learning rates scaling as $L^{-1-s_\gamma}$ under Adam are stable \citep{bordelon2024infinite, dey2025don}, but only $s_\gamma = -1$, the exponent of CompleteP, satisfies maximal balance. For $s_\gamma > -1$, the hidden-layer update in each block is smaller than the initial weights by a factor $L^{-1-s_\gamma}$, i.e., the blocks learn lazily, the failure mode that motivated CompleteP \citep{dey2025don}. In \Cref{app:depth}, we verify both cases on residual networks and transformers trained with SGD, SignSGD, and Adam.

\paragraph{Batch Size Recovers the SDE Rules.}
At a fixed number of training examples $BT$, a smaller batch size $B$ means more steps $T$ and a noisier gradient at each step. Averaging over the batch gives the gradient a mean of scale $\Theta(1)$ and a fluctuation of scale $\Theta(B^{-1/2})$. Over $T \propto B^{-1}$ steps, the mean accumulates coherently into a drift and the fluctuations incoherently into noise. Under SGD,
\begin{equation}
\label{eq:batch}
\mathrm{drift} \sim \eta\, T \propto \frac{\eta}{B}, \qquad \mathrm{noise} \sim \eta\, \sqrt{T}\, B^{-1/2} \propto \frac{\eta}{B},
\end{equation}
and maximal balance between the update and the initial weights at each activation gives $\eta \propto B$. Under Adam, when the noise dominates the second moment, $\sqrt{v} \sim B^{-1/2}$ and the updates are larger by a factor $\sqrt{B}$, so both terms scale as $\eta/\sqrt{B}$ and maximal balance gives $\eta \propto \sqrt{B}$, with $\epsilon \propto B^{-1/2}$ from balancing $\epsilon$ against $\sqrt{v}$. The moment averages and the independent weight decay are recurrences that decay at a rate $r$, equal to $1-\beta_1$, $1-\beta_2$, or $\lambda$, so maximal balance requires $rT = \Theta(1)$, and with $T \propto B^{-1}$ all three rates scale as $B$. These are precisely the rules derived from SDE models of stochastic gradient training for the learning rate, $\epsilon$, and the moment rates \citep{malladi2022sdes} and for the weight decay \citep{compagnoni2025adaptive}. Like the SDE analysis, this derivation assumes that the minibatch noise dominates the gradient at each step (\Cref{sec:exp:batch}).

\section{Experiments}
\label{sec:experiments}

\begin{figure*}[t]
\centering
\includegraphics[width=\textwidth]{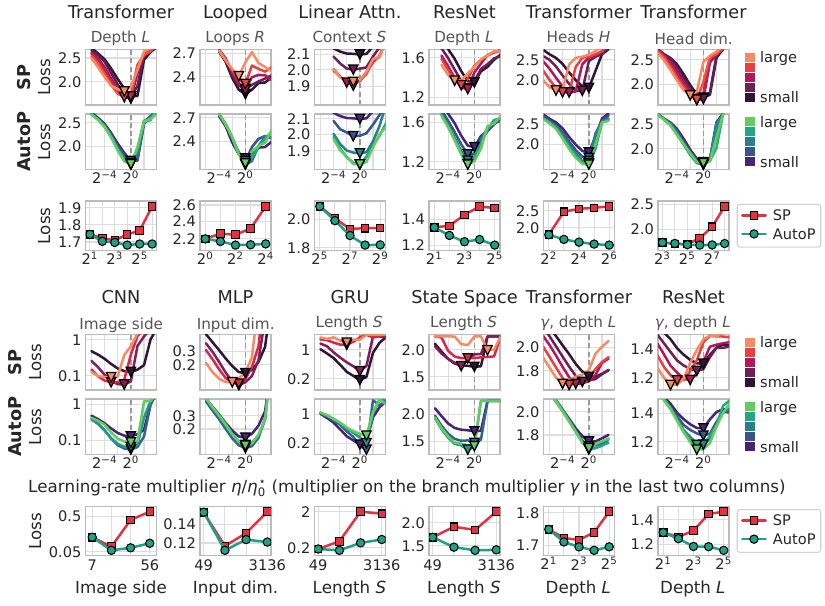}
\caption{\small\textbf{AutoP transfers hyperparameters across many sizes other than the width.} (\textbf{Top}) We scale the depth of a transformer, the recurrences of a looped transformer, the context length of linear attention, the depth of a ResNet, and the number of heads and the head dimension of a transformer. (\textbf{Bottom}) We scale the image side of a convolutional network (CNN), the input dimension of an MLP, and the sequence length of a gated recurrent unit (GRU) and of a state space model. The last two columns sweep the branch multiplier $\gamma$ over the depth of the transformer and the ResNet. Under AutoP, the base value stays close to optimal, while under SP the optimum shifts or the loss at the base value degrades, and at the largest size it is higher than under AutoP in all columns.}
\label{fig:loops}
\vspace{-0.5cm}
\end{figure*}

We now test whether the scaling rules that AutoP finds from the training code of each experiment transfer hyperparameters across sizes. We compare two parameterizations that start from the hyperparameters tuned at the smallest size, which we term the \emph{base values}: the standard parameterization (SP) leaves them and the program's default initialization unchanged as the size grows, while AutoP multiplies them by $n^{s_\omega}$. Following \citet{yang2021v}, we look for two signatures of correct scaling: the optimal hyperparameters remain stable across sizes, and the loss at the base values improves consistently with size. We plot the loss against a multiplier on the base value of each hyperparameter, so under perfect transfer a multiplier of one is optimal at all sizes. \Cref{tab:transfer} lists the shift of the optimum from the base value and the cost of transfer, i.e., the loss at the base value minus the best loss, for all panels. At the largest size, the loss at the base value is lower under AutoP than under SP in all panels, and in most of them it is also no higher than the best loss that SP reaches with the swept hyperparameter retuned. In this section, we deliberately use short runs of small models, which allows us to cover many architectures, optimizers, and sizes with full sweeps and several seeds. The models are mostly one or two transformer blocks trained on character-level OpenWebText \citep{Gokaslan2019OpenWeb} for $1000$ steps with our JAX \citep{jax2018github} implementation of AutoP, at widths up to $2^{10}$ with two to eight seeds (\Cref{app:suite,app:new-rules}). Scaling rules such as \mup\ describe a limit at a fixed number of training steps, so their transfer is most accurate in short runs. \Cref{app:exp-details} reports longer runs of larger models at widths up to $2^{12}$ and batch sizes up to $512$, including a mixture-of-experts transformer \citep{shazeer2017outrageously}, AdaMuon \citep{si2025adamuon}, and a Monarch-structured transformer \citep{dao2022monarch}, which previously required a dedicated derivation \citep{qiu2024compute}. \Cref{fig:hf-long} shows longer runs of four blocks of GPT-2 and LLaMA on BPE tokens.

\subsection{Width Scaling Across Architectures}
\label{sec:exp:arch}

We first fix the optimizer to Adam and scale the width of our two-block transformer and of a ResNet \citep{he2015resnet} on CIFAR-10 \citep{krizhevsky2009learning} (\Cref{fig:arch}). AutoP also finds a unique scaling rule for each of the $35$ Flax model families in HuggingFace Transformers \citep{wolf2020transformers} (\Cref{app:suite}). For twelve of them, including GPT-2 \citep{radford2019gpt2}, LLaMA \citep{touvron2023llama}, and BERT \citep{devlin2018bert}, we train one block as a causal language model at widths from $2^6$ to $2^{10}$, and we train the ViT \citep{dosovitskiy2022vit} on CIFAR-10. The rules differ across implementations, e.g., GPT-Neo does not scale its attention logits, so AutoP scales the key projection by an extra $D^{-1}$ relative to \mup. With the standard \mup\ rules on the unmodified GPT-Neo, the loss at the base learning rate reaches $2.18$ at width $2^{10}$, compared to $1.64$ under AutoP. For all six architectures in \Cref{fig:arch}, the loss at the base learning rate under AutoP stays close to the best loss at all widths. Across the twelve families, the optimal learning rate decreases by a factor of $4$ or more under SP and changes by at most a factor of two under AutoP (\Cref{fig:hf-transfer}).

\begin{figure*}[t]
\centering
\includegraphics[width=\textwidth]{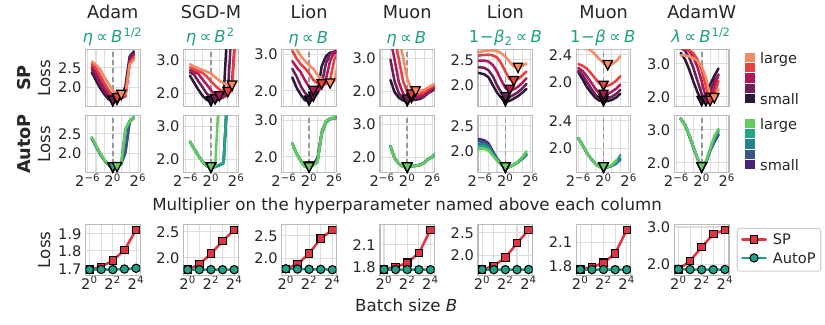}
\caption{\small\textbf{AutoP transfers hyperparameters across batch size with the rule it finds for each optimizer.} The columns train a two-block transformer with Muon or an Optax optimizer at batch sizes from $1$ to $16$, below the critical batch size, and sweep the hyperparameter in the rule shown above. SGD-M denotes SGD with momentum, and AdamW's weight decay $\lambda$ is swept on a small training set. Optax's AdamW multiplies $\lambda$ by the learning rate, so the rule $\lambda \propto B^{1/2}$ gives a decay per step that grows as $B$. Under SP, the optimum shifts and the loss at the base value increases with $B$. Under AutoP, the optimum stays near the base value and the loss is nearly constant.}
\label{fig:batch}
\vspace{-0.5cm}
\end{figure*}

\subsection{Width Scaling Across Optimizers}
\label{sec:exp:opt}

We next fix the architecture to the two-block transformer and vary the optimizer. Entrywise optimizers such as Adam and optimizers that orthogonalize the momentum of the weight matrices, such as Muon \citep{jordan2024muon, liu2025muon}, require different per-layer learning rates, which prior work derived separately for each optimizer \citep{everett2024scaling, pethick2025training}. AutoP derives these rules from the training code, and we apply it to the Optax implementations \citep{deepmind2020jax} of twelve optimizers, including Muon, Lion \citep{chen2023symbolic}, and schedule-free AdamW (SF-AdamW) \citep{defazio2024road}. We also apply it to five further optimizers that act on entire weight matrices: Shampoo, SOAP, NorMuon \citep{li2025normuon}, and Hyperball \citep{wen2026hyperball} with Adam (AdamH) and with Muon (MuonH) as the base optimizer (\Cref{fig:opt}). The rules differ across optimizers, with $\eta \propto D^{-1}$, $D^{-1/2}$, or $D^{0}$ for the hidden matrices. Under these rules, the optimal learning rate stays within a factor of two for all seventeen optimizers, in contrast to SP, where it decreases by a factor of up to $64$ (\Cref{fig:opt-transfer,fig:matrix-transfer}, with $\epsilon = 10^{-3}$ for SOAP).

\subsection{Scaling Depth, Recurrence, and Context Length}
\label{sec:exp:loops}

Beyond width, we scale depth, recurrence, context length, and further sizes of small models, with details in \Cref{app:new-rules}. For depth, AutoP selects the branch multiplier $\gamma \propto L^{-1}$ of CompleteP (\Cref{sec:method:examples}) for a transformer and for a ResNet, and the learning rate transfers from $2$ to $64$ blocks of the transformer (\Cref{fig:loops}). The branch multiplier also transfers: under SP its optimum decreases roughly as $L^{-1}$, while under AutoP it stays nearly fixed. Recurrence and the context length of the MLP-Mixer have no accepted scaling rule. For a looped transformer \citep{dehghani2019universal, giannou2023looped, saunshi2025reasoning}, which applies a stack of $L$ weight-tied blocks $R$ times, the rule is $\gamma \propto (LR)^{-1}$, the analog of CompleteP for recurrence. Concurrent work \citep{wang2026loop} derives the same factor $R^{-1}$ for looped transformers. Linear attention accumulates a state over the $S$ positions of a sequence, and AutoP gives an attention multiplier $\kappa \propto S^{-1}$ (\Cref{app:attn}), matching the normalization of the original linear attention \citep{katharopoulos2020transformers}. For the MLP-Mixer \citep{tolstikhin2021mlp}, the context length is the width of the $S \times S$ token-mixing matrix, and AutoP gives \mup\ along it (\Cref{app:exp-loops}). For context length, these rules assume that the statistics of the data do not change with $S$, as when the same images are processed at a higher resolution (\Cref{app:limitations}).

\paragraph{Additional Sizes.}
The same procedure applies to further sizes, such as the number of heads and the head dimension of a transformer, the sequence length of recurrent and state space models, and the resolution of an input image. Under AutoP, the base value is within a factor of two of the optimum in all columns of \Cref{fig:loops}, while under SP the optimum shifts or the loss at the base value degrades (see also \Cref{fig:axes-transfer}). The rules for several sizes also transfer when applied at once (\Cref{app:ladder}).

\subsection{Scaling Batch Size}
\label{sec:exp:batch}

Finally, we scale the batch size $B$ at a fixed budget of training tokens. For Adam, AutoP recovers the SDE rules of \Cref{sec:method:examples} \citep{malladi2022sdes}, and for weight decay it gives a decay per step that grows as $B$, consistent with the timescale argument of \citet{wang2024set}. Most other optimizers have no accepted batch-size rule, and AutoP derives one from each optimizer's code, with learning rates scaling from $B^0$ for Adagrad to $B^2$ for Optax's SGD with momentum, which accumulates its momentum without the factor $1-\beta$ (\Cref{fig:batch,fig:batch-mlp}).

These rules describe training below the critical batch size, where minibatch noise limits the learning rate. In this regime, the loss curves under AutoP nearly coincide across batch sizes, while under SP the optimal learning rate increases by a factor of up to $32$ (\Cref{fig:batch}). The moment rates and the weight decay transfer in the same way, as shown for Lion's $1-\beta_2$ and AdamW's weight decay on a small training set, where the optimum under SP grows by a factor of $8$. When only the learning rate is scaled, the loss at the base learning rate increases with $B$ (\Cref{fig:batch-lr-only}). Whole configurations transfer as well: most of $48$ random configurations of AdamW's hyperparameters reach nearly the same loss at $B = 16$ as at $B = 1$ under AutoP, while few do under SP (\Cref{fig:batch-configs}). The learning rates of ADOPT at $B = 1$ and of Adamax do not transfer (\Cref{app:new-rules}). Above the critical batch size, the loss increases with $B$ under SP and AutoP (\Cref{fig:batch-critical}).

For Muon, which has no accepted batch-size rule \citep[see][for the related Scion optimizer]{filatov2025optimal}, AutoP gives $1-\beta \propto B$ and the linear rule $\eta \propto B$, since Muon orthogonalizes the momentum and does not divide it by an estimate of the noise. Both rules transfer (\Cref{fig:batch}), also in longer runs at batch sizes from $16$ to $512$ (\Cref{app:exp-batch}). The same rule appears in concurrent work as an SDE scaling candidate for Muon \citep{dang2026best}.

\section{Discussion}

Scaling rules for hyperparameters have so far been derived separately for each architecture, optimizer, and scaling axis. Our results suggest that they follow from a single principle and differ only in the sums of the program and the correlations of their terms. Since this principle can be evaluated on the training code itself, AutoP makes scaling a new architecture or optimizer a matter of running a program rather than deriving a theory.

This work leaves open several questions that we find important and interesting. The first is how hyperparameters should scale with the amount of data. Compute-efficient scaling grows the number of training tokens along with the model size \citep{kaplan2020scaling, hoffmann2022training}, yet existing rules along this axis are largely empirical \citep{bergsma2025power, mlodozeniec2026completed}, and AutoP applies only to sizes that leave the data unchanged (\Cref{app:limitations}). A second question is when the balanced limit is also the one with the lowest loss, which our experiments support but do not prove. A third is how finite-size corrections \citep{qiu2025hyperparameter} change these rules at realistic sizes. As AutoP automates the asymptotic scaling rules at fixed data, we expect these questions, and the scaling of data in particular, to become the main bottlenecks for robust and automatic scaling in realistic settings.

\begin{ack}
We thank Alan Nawzad Amin for helpful discussions. Claude Fable 5, Opus 5.5, and Fable 5.2 assisted in implementing AutoP in JAX, running experiments, and writing. This work was supported by Google's TPU Research Cloud (TRC) program: \url{https://sites.research.google/trc/}. SQ thanks the support of the Two Sigma PhD Fellowship.
\end{ack}

\bibliographystyle{plainnat}
\bibliography{ref}

\newpage
\appendix
\crefalias{section}{appendix}
\crefalias{subsection}{appendix}

\section{Using AutoP}
\label{app:usage}

AutoP takes a function that builds the training program at a given size and the name of the size to scale, and solves for the exponent of each initialization scale and hyperparameter. The program is ordinary JAX code that runs training and returns the final loss. The example below solves for the width of a three-layer MLP trained with Adam, applies the rule at $16$ times the base width, and checks a second parameterization.

{\scriptsize
\begin{verbatim}
import jax, jax.numpy as jnp, numpy as np
from autop import autop, check

def program_at(sizes):                              # builds the training program at a given size
    n, keys = sizes["width"], jax.random.split(jax.random.PRNGKey(0), 5)
    params = {"W0": jax.random.normal(keys[0], (n, 8)), "W1": jax.random.normal(keys[1], (n, n)),
              "w": jax.random.normal(keys[2], (n,))}
    data = {"x": jax.random.normal(keys[3], (4, 8)), "y": jax.random.normal(keys[4], (4,))}
    hp = {"lr": {k: np.float32(1e-2) for k in params},
          "eps": {k: np.float32(1e-8) for k in params}}

    def train(params, data, hp):                    # the whole training program
        def loss(p):
            h = jax.nn.relu(data["x"] @ p["W0"].T)
            h = jax.nn.relu(h @ p["W1"].T)
            return jnp.mean((h @ p["w"] - data["y"]) ** 2)

        def adam(state, t):
            p, m, v = state
            g = jax.grad(loss)(p)
            m = {k: 0.9 * m[k] + 0.1 * g[k] for k in p}
            v = {k: 0.999 * v[k] + 0.001 * g[k] ** 2 for k in p}
            step = {k: hp["lr"][k] * m[k] / (jnp.sqrt(v[k]) + hp["eps"][k]) for k in p}
            return ({k: p[k] - step[k] for k in p}, m, v), None

        zeros = {k: jnp.zeros_like(x) for k, x in params.items()}
        (trained, _, _), _ = jax.lax.scan(adam, (params, zeros, zeros), jnp.arange(4))
        return loss(trained)

    return train, (params, data, hp)

rule = autop(program_at, base={"width": 64}, symbol="width")   # solve for the exponents in the width
print(rule)
train, (params, data, hp) = program_at({"width": 1024})
params, hp = rule.apply(params, hp, 16)                        # rescaled to 16x the base width
lazy = {**rule.exponents, "hp:lr/W1": -1.5}                    # a smaller hidden-layer learning rate
print(check(program_at, {"width": 64}, "width", lazy))
\end{verbatim}
}

\noindent The first \texttt{print} gives the exponents, where an exponent $s$ means that the hyperparameter scales as $D^s$, and AutoP recovers \mup\ for Adam, including the scaling of $\epsilon$:

{\scriptsize
\begin{verbatim}
Result(meets=True, 1 answer, 2 exact symmetries, exponents (range where not unique):
  init:W0    +0
  init:W1    -0.5
  init:w     -1
  hp:eps/W0  -1
  hp:eps/W1  -1
  hp:eps/w   +0
  hp:lr/W0   +0
  hp:lr/W1   -1
  hp:lr/w    -1
  ...)
\end{verbatim}
}

\noindent The call to \texttt{check} evaluates maximal balance for given exponents and reports where it is violated. With the exponent of the hidden-layer learning rate lowered by $\tfrac12$, the hidden layer is in the lazy regime, and the output shows that at the second ReLU the update of \texttt{W1} is smaller than its initial value by a factor $D^{-1/2}$:

{\scriptsize
\begin{verbatim}
Check(meets=False, 2 requirements missed:
  missed: term:gt:dW:W1,max#0 by -0.5 next to init:W1,max#0  (at usage.py:15 (loss))
  missed: term:max:dW:W1,max#0 by -0.5 next to init:W1,max#0  (at usage.py:15 (loss))
  instructions: max#0 at usage.py:14 (loss))
\end{verbatim}
}

\noindent A program can take several sizes, in which case we call AutoP once for each size that is scaled. For example, when \texttt{program\_at} builds a residual network from a width and a depth and the hyperparameters include a multiplier \texttt{gamma} on the residual branches, the calls are
{\scriptsize
\begin{verbatim}
sizes = {"width": 64, "depth": 4}
rules = {s: autop(program_at, base=sizes, symbol=s) for s in sizes}       # one call per size
train, (params, data, hp) = program_at({"width": 64, "depth": 32})
params, hp = rules["depth"].apply(params, hp, 8)                          # rescaled to 8x the base depth
\end{verbatim}
}
\noindent AutoP then gives \mup\ for the width and, for the depth, $\gamma \propto L^{-1}$ with Adam's $\epsilon \propto L^{-1}$ inside the blocks.

\section{How AutoP Is Implemented}
\label{app:implementation}

This section describes how our implementation applies the principle of \Cref{sec:method} to a training program written in JAX. The implementation has three parts: it traces the program into a sequence of instructions, interprets these instructions on abstract values that track how each value scales as a function of the exponents $s_\Omega$, and solves the resulting constraints for $s_\Omega$ (\Cref{alg:autop}).

\begin{algorithm}[h]
\caption{AutoP}
\label{alg:autop}
\begin{algorithmic}[1]
\REQUIRE a training program $P$ with hyperparameters $\Omega$, and the sizes that grow with $n$
\STATE Trace $P$ at sizes $n$ and $2n$, and match the two traces to find the exponent of each array dimension, loop length, and size-dependent constant
\STATE Initialize $s_\Omega$ to the exponents of the original program
\REPEAT
\STATE Interpret $P$ on abstract values at $s_\Omega$, tracking the scale, mean, Gaussian parts, and terms of each value, and iterating each loop to its fixed point
\STATE Collect the terms at the input of each nonlinear instruction and the decay rates of each loop
\STATE Express maximal balance and the gauge as piecewise-linear functions of $s_\Omega$
\STATE Solve the resulting local linear program within a trust region, and update $s_\Omega$
\UNTIL{all constraints are satisfied}
\STATE \textbf{return} $s_\Omega$, and the range of each exponent if the solution is not unique
\end{algorithmic}
\end{algorithm}

\paragraph{Tracing the Program.}
We trace the full training program, including the optimizer and the loop over training steps, into a JAX expression consisting of primitive instructions such as matrix products, elementwise functions, reductions, and loops. To determine which sizes grow, we trace the program at two sizes, $n$ and $2n$, and match the two traces instruction by instruction. An array dimension with a length that changes by a factor $2^{e}$ scales as $n^{e}$. This procedure treats width, depth, context length, and batch size in the same way, and it also applies to loop lengths and to size-dependent constants in the program, such as the $1/d_\mathrm{head}$ multiplier of attention logits.

\paragraph{Abstract Values and Gaussian Parts.}
The interpreter replaces each value $x$ in the program with an abstract value that describes how $x$ scales, and stores its exponent $s_x$ as a piecewise-linear function of $s_\Omega$. To determine how a sum over a growing dimension scales, the abstract value also tracks how $x$ depends on the independent sources of randomness in the program. These sources are the initial weight matrices, which have independent Gaussian entries, the training data, which are sampled independently at each step, and any noise sampled by the program itself, which we identify by its random key. We decompose $x$ into a part with a nonzero mean and parts that fluctuate with each source $g$, and track the scale of each part, denoted $s_{\bar x}$ for the mean and $d_g(x)$ for the dependence on $g$. As in \Cref{sec:method:scales}, a sum of $K = n^{E}$ summands then scales as $n^{E}$ through the mean and through products of parts that depend on the same source along the summed dimension, and as $n^{E/2}$ through all other parts. We compute the moments of products of Gaussian parts using Wick's theorem.

\paragraph{Matrix Products.}
Matrix products follow the rules of Tensor Programs \citep{yang2021infty, yang2023iv}, expressed in exponents. If $x$ is independent of an initial matrix $W_0$ with entries of scale $n^{s_\sigma}$, the product $W_0 x$ over $n^{E}$ inputs is a new Gaussian vector with exponent $s_\sigma + s_x + \tfrac12 E$, which becomes a new source of randomness for subsequent instructions. If $x$ depends on $W_0$ through its transpose, e.g., when the forward pass of the next step applies $W_0$ to a vector that depends on the backward signal $W_0^\top y$, the product contains an additional coherent term with exponent $2 s_\sigma + s_y + E$. For updates, an SGD update $\Delta W = -\eta\, \delta x^\top$ applied to an input $x'$ gives $-\eta\, \delta\, (x^\top x')$, where the inner product $x^\top x'$ is a coherent sum if $x$ and $x'$ share a mean or depend on the same sources. We treat the Adam and Muon updates, which are elementwise or matrix functions of such outer products, as functions of the row and column factors of the gradient, which preserves their alignment with the input of the layer.

\paragraph{Nonlinear Instructions.}
We expand a nonlinear instruction $\phi$ around the dominant part $x_\star$ of its input,
\begin{equation}
\phi(x) = \phi(x_\star) + \phi'(x_\star)\,(x - x_\star) + \tfrac12\, \phi''(x_\star)\,(x - x_\star)^2 + \cdots,
\end{equation}
which gives the scale of each part of the output. For a transcendental instruction, such as an exponential or a hyperbolic tangent, each part of the input appears in the output at the same scale, since maximal balance requires the input to be $\Theta(1)$. The output has an additional constant part $\phi(0)$ if it is nonzero. A homogeneous instruction of degree $y$, such as a power $|x|^y$, a square root, a ReLU, or a division by $x$ with $y = -1$, maps a part with exponent $s$ to a part with exponent $s + (y - 1)\, s_{x_\star}$. We treat the logarithm as a homogeneous instruction, since $\log(n^{s} c) = s \log n + \log c$ is $\Theta(1)$ up to a factor $\log n$ for any $s$. In all cases, the output depends on the same sources as the input, but nonlinearly, so its parts acquire a mean. A quotient $a/b$ is the product of $a$ and $b^{-1}$, unless $b$ depends on the same entry of $a$, as in Adam's normalized update $m/\sqrt{v}$, in which case we treat the quotient as a nonlinear function of $a$. We treat a comparison as the unit step function of the difference of its operands, which is homogeneous of degree zero, so the derivatives of a ReLU, a maximum, or a clip produced by automatic differentiation follow from the product rule.

\paragraph{Loops and the Steady State of Training.}
A loop over layers, positions, or training steps is a sum over its iterations, and we interpret it by iterating the abstract value of its state until it reaches a fixed point. In a loop of length $n^{e}$, an increment that is independent across iterations, such as the minibatch noise at each step, adds $\tfrac12 e$ to the exponent of the state, while any other increment adds $e$. A state that decays at a rate $r$, as in a moving average $m \leftarrow (1 - r)\, m + r\, g$ or under weight decay, averages over $\min(n^{e}, 1/r)$ iterations. We identify the rate $r$ from the coefficient of the previous state in the update of the state, and require $r n^{e} = \Theta(1)$ for the implicit exponential (\Cref{sec:method:principle}), for loops of both growing and fixed length. Training is the outermost loop, and we evaluate the principle at its fixed point, i.e., the step after which the exponents no longer change. This steady state is necessary because the alignment between the trained weights and their inputs builds up over multiple steps and is absent in a program with a single training step.

\paragraph{Evaluating Maximal Balance.}
An abstract value also tracks its terms, and a term is itself an abstract value labeled by its factors: the initial values and updates of the parameters it contains, and the earlier nonlinear instructions that it depends on. A product multiplies the terms of its operands, a sum takes their union, and the output of a nonlinear instruction is a single term labeled by the instruction. The following cases require additional care in how the terms are identified. First, the product of a value with a function of the same value, such as $x\, \mathrm{rsqrt}(\overline{x^2})$ in a normalization or $x\, \Phi(x)$ in GELU, is treated as a single nonlinear function of the value. Second, the rows of an initial matrix are independent, so a weight matrix with an output that the program splits into blocks is treated as a separate initial matrix for each block, with shared hyperparameters. An example is a single projection that computes the queries, keys, and values of attention. Third, inside the training loop, each parameter has exactly two terms after each step, i.e., its initial value, decayed under weight decay, and its update. Fourth, AutoP marks the gradient when tracing the program, and all values computed from the gradient alone, such as its square, its norm, or its moment averages, form a single term. The intermediate values of the backward pass therefore do not give rise to separate terms. Finally, numerical safeguards, such as the $10^{-6}$ added inside a normalization, are taken to zero and do not count as terms. At each input of a nonlinear instruction, maximal balance then compares the largest term of each label with the scale of the input, and requires the input of each transcendental instruction to be $\Theta(1)$. We never drop small terms, since detecting a negligible term is the purpose of maximal balance. To bound the cost, each value has a maximum number of terms, beyond which the smallest terms are merged while retaining the scale of the smallest factor.

\paragraph{The Activation Gauge.}
The activation gauge fixes the exact symmetries of the program by requiring the output of the first instruction that uses each parameter to be $\Theta(1)$ at initialization with all multipliers set to one. Here a multiplier is any hyperparameter that the forward pass reads other than an initialization scale, such as a branch multiplier, an attention multiplier, or a temperature. The gauge therefore determines the initialization scales that maximal balance leaves free, while the multipliers account for the remaining scaling. To find the symmetries, we assign an unknown exponent to every value and solve the linear constraints imposed by the instructions. Numerical safeguards impose no constraint, so the scale of a residual stream that is only used through normalizations is a symmetry fixed by the gauge. We impose the gauge on the parameters in the order in which the program first uses them. Some instructions break a symmetry without affecting any comparison, e.g., global-norm clipping breaks the relative rescaling of different layers, but the clipping threshold can scale with the gradient norm, so maximal balance does not distinguish between such rescalings. The gauge also fixes these directions, and AutoP reports them alongside the exact symmetries.

\paragraph{Solving.}
At the current exponents, the interpreter gives each scale as an affine function of $s_\Omega$ in the current region. A constraint compares one term of an input with the other terms, so it is the minimum of a few affine functions, which is an exact local model of the constraint. We maximize this model with a linear program within a trust region, move to the solution, and repeat until all constraints are satisfied. We then report the range of each exponent over the set of solutions, which identifies the exponents that are not uniquely determined (\Cref{sec:method:principle}).

\section{Rules That AutoP Recovers}
\label{app:suite}

In this section, we test whether AutoP recovers known scaling rules. We consider a suite of small training programs (\Cref{tab:suite}), the training code of our experiments, unmodified Optax optimizers and HuggingFace models, and randomly generated programs. Throughout, an exponent $s$ means that the hyperparameter scales as the $s$th power of the size being scaled, and $D_\mathrm{in}$ and $D_\mathrm{out}$ denote the fan-in and fan-out of a layer.

\paragraph{Validation Suite.}
For each program in \Cref{tab:suite}, we verify that the listed exponents satisfy maximal balance at the steady state of training and that changing any single exponent by $\tfrac12$ violates it, showing that the principle selects these exponents and no nearby alternatives. We also search over directions in which several exponents change simultaneously and find that maximal balance is preserved only along the exact symmetries of the program. Finally, AutoP finds the listed exponents when initialized from the original program, within seconds for most programs and within minutes for the largest ones.

\paragraph{Training Code of Our Experiments.}
We run AutoP directly on the training code of the longer runs in \Cref{app:exp-details}. For the default transformer of these runs, AutoP finds \mup\ for width in under a minute and CompleteP for depth in a few minutes on a CPU, and both solutions are unique up to the exact symmetries of the program. For the optimizers in \Cref{app:exp-opt}, it recovers the rules in \Cref{tab:suite}, i.e., Adam's \mup\ rules for both Adam and SignSGD, the spectral learning rates $\eta \propto (D_\mathrm{out}/D_\mathrm{in})^{1/2}$ for Muon, and $\eta \propto 1/D_\mathrm{in}$ for AdaMuon. For width, AutoP also finds a unique solution satisfying maximal balance for the Monarch, mixture-of-experts, linear-attention, and MLP-Mixer architectures, and \mup\ for the ResNet with the number of channels as the width. For the mixture of experts, the solution treats the experts as hidden layers and the router as an output layer. For the other axes in \Cref{fig:loops-scale}, AutoP gives $\gamma \propto R^{-1}$ for the looped transformer with all other exponents unchanged, \mup\ for the token-mixing matrix of the MLP-Mixer, and the $1/S$ normalization of linear attention. The gauge places this normalization on the initialization and learning rate of the output projection with $\kappa$ fixed, which is equivalent to $\kappa \propto S^{-1}$ by an exact symmetry. For batch size at a fixed number of training tokens, AutoP recovers the rules of \Cref{sec:exp:batch} for all parameters under Adam. Under Muon, it gives $\eta \propto B$ and $1-\beta \propto B$ for the hidden matrices trained by Muon, and the Adam rules for the embeddings and the readout.

\paragraph{Unmodified Optax Optimizers.}
Library implementations of optimizers differ from their textbook form, e.g., they guard against division by zero, clamp norms to small constants, and accumulate gradients inside conditionals. Applied directly to the Optax implementations \citep{deepmind2020jax}, AutoP recovers Adam's \mup\ rules for AdamW, Lion, AdaBelief, Yogi, RMSprop, Adagrad, and SM3, and SGD's \mup\ rules for SGD with Nesterov momentum, with the clipping threshold scaling as the global gradient norm. It gives the layerwise learning rates of LAMB (\Cref{tab:suite}) for LAMB, LARS, and Adafactor, each of which scales the update by the norm of the corresponding parameter, and Muon's spectral learning rates for both Muon and NovoGrad, which normalizes each layer's gradient.

\begin{figure}[tbp]
\centering
\includegraphics[width=\textwidth]{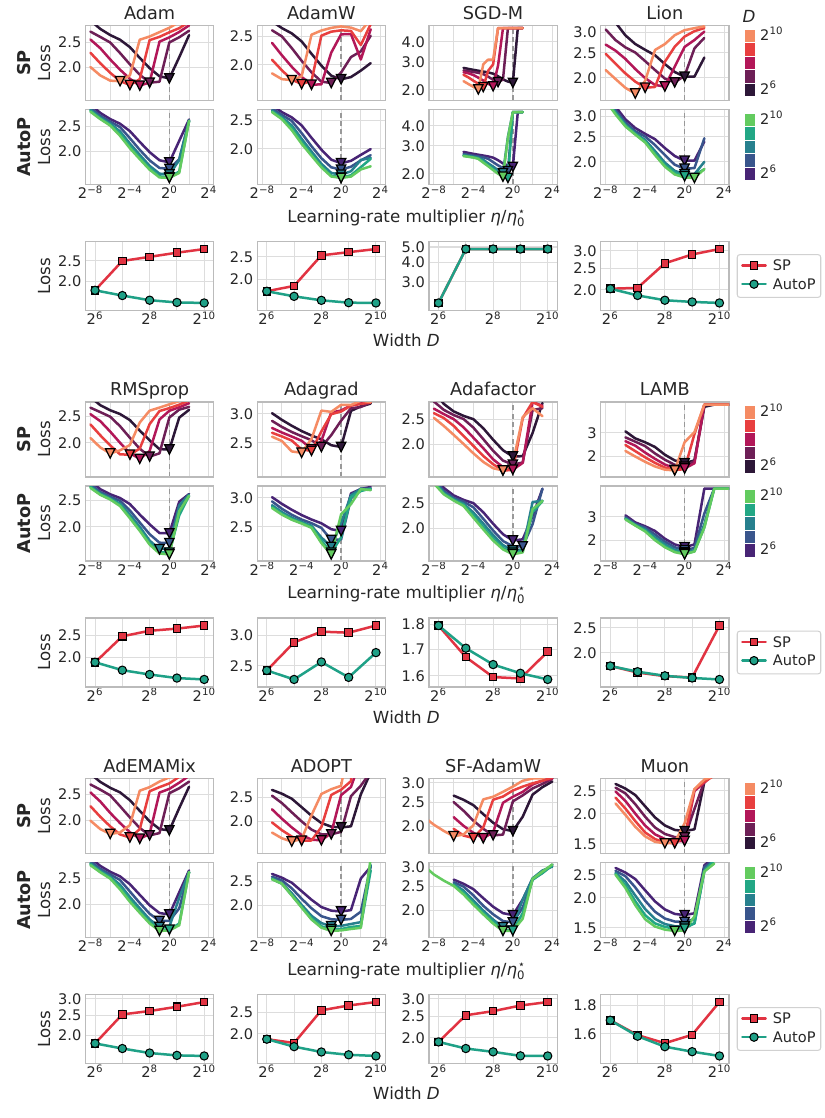}
\caption{\small\textbf{AutoP transfers the learning rate across width for twelve Optax optimizers.} The columns train a two-block transformer on character-level OpenWebText for $1000$ steps, one Optax optimizer per column at its default hyperparameters, over widths from $D = 2^6$ to $D = 2^{10}$ (two seeds). SGD-M denotes SGD with momentum and SF-AdamW denotes schedule-free AdamW. (\textbf{Top}) Under SP, i.e., the standard initialization with a single learning rate for all parameters, the optimal learning rate decreases with width. (\textbf{Middle}) Under AutoP, which scales the initialization and the hyperparameters of each parameter from their values at width $2^6$, the optimal learning rate is nearly constant. (\textbf{Bottom}) At the base learning rate, the loss improves with width under AutoP and degrades under SP for most optimizers. For SGD-M, this learning rate is the largest stable one at width $2^6$ and training diverges at larger widths under SP and AutoP. $\blacktriangledown$ marks the optimum of each curve, and darker curves correspond to smaller widths.}
\label{fig:opt-transfer}
\end{figure}

We test these rules by training a two-block transformer on character-level OpenWebText \citep{Gokaslan2019OpenWeb}, in batches of $64$ sequences of $64$ characters, with the Optax implementations of twelve optimizers at their default hyperparameters, over widths from $64$ to $1024$ (\Cref{fig:opt-transfer}). Under SP, the optimal learning rate decreases with width for all twelve optimizers, by a factor of more than $10$ for nine of them. The decrease is a factor of $2$ to $4$ for LAMB, Adafactor, and Muon, which scale their updates by the norm of the parameter or normalize them in the spectral norm. Under AutoP, the optimal learning rate stays within a factor of two of the base value for all optimizers, and the loss at the base learning rate improves with width, whereas under SP it degrades for the nine optimizers with a large shift. The exceptions are SGD with momentum and Adagrad, for which the optimal learning rate at width $64$ is the largest stable one. At larger widths, training is stable only at half this learning rate, where the loss under AutoP again improves with width.

\begin{figure}[tbp]
\centering
\includegraphics[width=\textwidth]{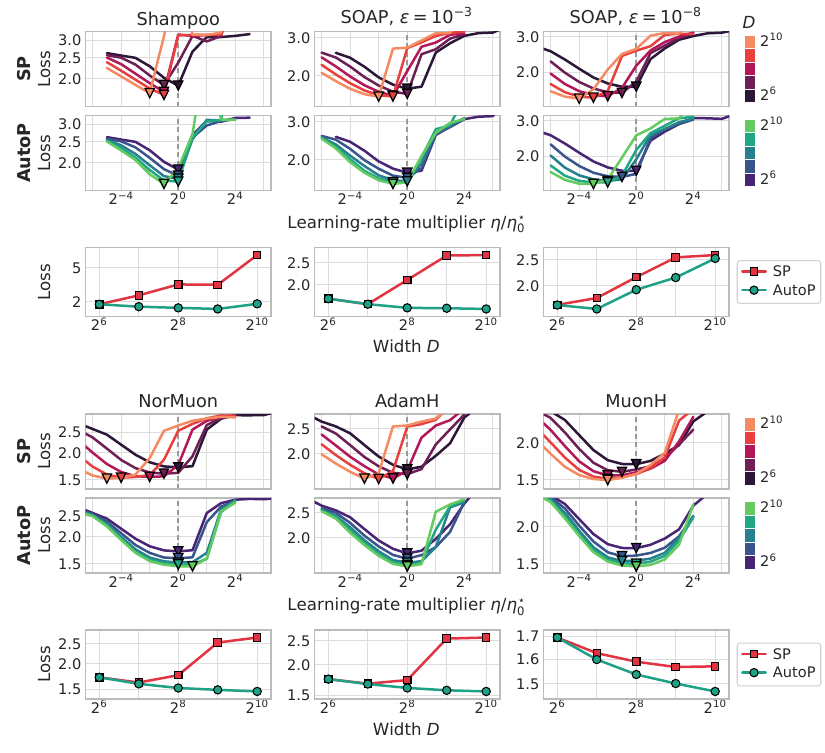}
\caption{\small\textbf{AutoP transfers the learning rate across width for matrix optimizers.} The columns train the two-block transformer of \Cref{fig:opt-transfer} for $1000$ steps, one optimizer per column on the hidden matrices with Adam on the other parameters, over widths from $D = 2^6$ to $D = 2^{10}$ (two seeds). Here Shampoo and SOAP recompute their eigendecompositions every $10$ steps. (\textbf{Top}) Under SP, the optimal learning rate decreases with width. (\textbf{Middle}) Under AutoP, the optimal learning rate is nearly constant, except for SOAP with a negligible $\epsilon$, where it decreases under SP and AutoP. (\textbf{Bottom}) We show the loss at the base learning rate at all widths. $\blacktriangledown$ marks the optimum of each curve, and darker curves correspond to smaller widths.}
\label{fig:matrix-transfer}
\end{figure}

\paragraph{Matrix Optimizers.}
We run the same experiment for five optimizers that act on entire weight matrices and are not part of Optax: Shampoo \citep{gupta2018shampoo}, SOAP \citep{vyas2024soap}, NorMuon \citep{li2025normuon}, and Hyperball \citep{wen2026hyperball} with Adam (AdamH) and with Muon (MuonH) as the base optimizer (\Cref{fig:matrix-transfer}). We apply each to the hidden matrices and Adam to the embeddings, the gains, and the readout. For Shampoo and SOAP, AutoP gives Muon's spectral learning rates, i.e., $\eta \propto D^0$ for the hidden matrices, with $\epsilon$ at the scale of the preconditioner's eigenvalues for Shampoo and of the rotated gradient for SOAP \citep{ishikawa2023parameterization, qiu2025hyperparameter}. NorMuon orthogonalizes the momentum as Muon does and then rescales the update to a fixed root mean square, so AutoP gives Adam's rule $\eta \propto D^{-1}$. Under these rules, the optimal learning rate of Shampoo and NorMuon stays within a factor of two from width $64$ to $1024$, while under SP it decreases by a factor of $4$ and $32$, respectively. For Shampoo at width $1024$, the optimum is half the base learning rate and is the largest stable learning rate, so the loss at the base learning rate rises to $1.89$ from $1.64$ at width $512$. For SOAP, AutoP leaves the hyperparameters of the hidden matrices unchanged, so SP and AutoP nearly coincide and the outcome depends on $\epsilon$. With $\epsilon = 10^{-3}$, which is comparable to the entries of the rotated gradient as maximal balance requires, the optimal learning rate under AutoP stays within a factor of two. The loss at the base learning rate then improves with width under AutoP, while under SP it degrades beyond width $128$. With a negligible $\epsilon = 10^{-8}$, SOAP also normalizes the entries of the rotated gradient that are dominated by minibatch noise, and the optimal learning rate decreases with width under SP and AutoP as it does for Adam.

Hyperball constrains each weight matrix to a sphere of radius $R$ and takes steps of relative magnitude $\eta$, i.e., $W \leftarrow R\, \mathcal{N}(W - \eta R\, \mathcal{N}(U))$. Here $U$ is the update of the base optimizer and $\mathcal{N}$ divides a matrix by its Frobenius norm. \citet{wen2026hyperball} set $R$ to the norm of the initial weights, and we treat it as a hyperparameter of each matrix. For the output of a layer to change by $\Theta(1)$, the relative step must decrease as $D^{-1/2}$, so the step becomes negligible compared to the weights inside the radial projection and no exponents satisfy maximal balance exactly (\Cref{app:readings}). In the rule where only this term is negligible, which we verify with AutoP, $R$ follows the Frobenius norm of the initialization that AutoP finds, i.e., $R \propto D^{1/2}$ for the hidden matrices and $R \propto D^0$ for the keys, and $\eta \propto D^{-1/2}$. Under this rule, the optimal learning rate is constant for AdamH and stays within a factor of two for MuonH. Under SP, which sets $R$ to the norm of the standard initialization, it decreases by a factor of $8$ and $4$, respectively.

\paragraph{Unmodified HuggingFace Models.}
We run AutoP on all $35$ Flax model families in the HuggingFace Transformers library, using one block of each model trained with Adam. We untie the readout from the token embedding through the model configuration, except for the BART family and Whisper, which do not support untying. AutoP finds a unique solution for each family, and the solution satisfies maximal balance for all but two of them (\Cref{tab:hf}). The solutions agree with \mup\ outside the attention layers, up to the exact symmetries of the program, and inside the attention layers they depend on how each implementation scales the logits. Since \mup\ divides the logits by $d_\mathrm{head}$, an implementation that divides them by $\sqrt{d_\mathrm{head}}$ requires an additional factor $D^{-1/2}$, which AutoP places on the keys, and an implementation that does not scale the logits requires a factor $D^{-1}$ on the keys. GPT-2 and BLOOM compute the queries, keys, and values with a single matrix, so AutoP splits the factor $D^{-1/2}$ between the queries and the keys. The fused projection is then a factor $D^{-1/4}$ below \mup, with an initialization $\propto D^{-3/4}$ and a learning rate $\propto D^{-5/4}$, and the output projection of the attention layer is a factor $D^{1/4}$ above \mup\ to compensate for the smaller values. AutoP also adapts to less common implementation choices, e.g., Wav2Vec2 normalizes the weight of its positional convolution over all input and output channels, so its output is $\Theta(1)$ only if the gain scales as $D^{1/2}$, as AutoP prescribes. The library instead initializes the gain at $\Theta(1)$, and the positional embedding then vanishes as $D^{-1/2}$. Similarly, Gemma multiplies its embedding by $\sqrt{D}$ and normalizes the residual stream before each block and before the readout, making the scale of the residual stream an exact symmetry. The gauge then places the output projections of the blocks a factor $D^{1/2}$ above \mup, which is equivalent to \mup\ with a smaller embedding. The two exceptions are BlenderbotSmall and Marian, in which the first attention layer acts on a learned embedding table without a preceding normalization. The contribution of the initial embedding table to the logits is then an incoherent sum, a factor $D^{-1/2}$ smaller than the logits. Since no choice of exponents restores this term without making another term diverge, AutoP finds the solution in which only this term at initialization is negligible (\Cref{app:readings}).

\begin{figure}[tbp]
\centering
\includegraphics[width=\textwidth]{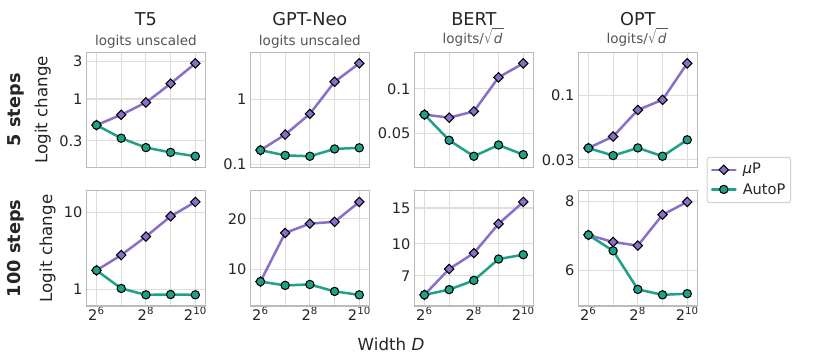}
\caption{\small\textbf{Under AutoP, the change in the attention logits does not grow with width.} The columns train one block of four unmodified HuggingFace models with Adam at widths from $D = 2^6$ to $D = 2^{10}$, on batches of $16$ sequences of $16$ tokens (two seeds). (\textbf{Top}) After five steps, the change in the attention logits grows with width under the standard \mup\ rules, which do not account for how each implementation scales the logits, and is nearly constant or decreases under AutoP. (\textbf{Bottom}) The same holds after $100$ steps, except for BERT, where wider models fit the task more sharply and the change grows under the standard \mup\ rules and under AutoP, though more slowly under AutoP. T5 is trained on a copy task and we measure the self-attention logits of its encoder. The other models are trained to predict the first token of the sequence.}
\label{fig:coord-grid}
\end{figure}

\begin{figure}[tbp]
\centering
\includegraphics[width=\textwidth]{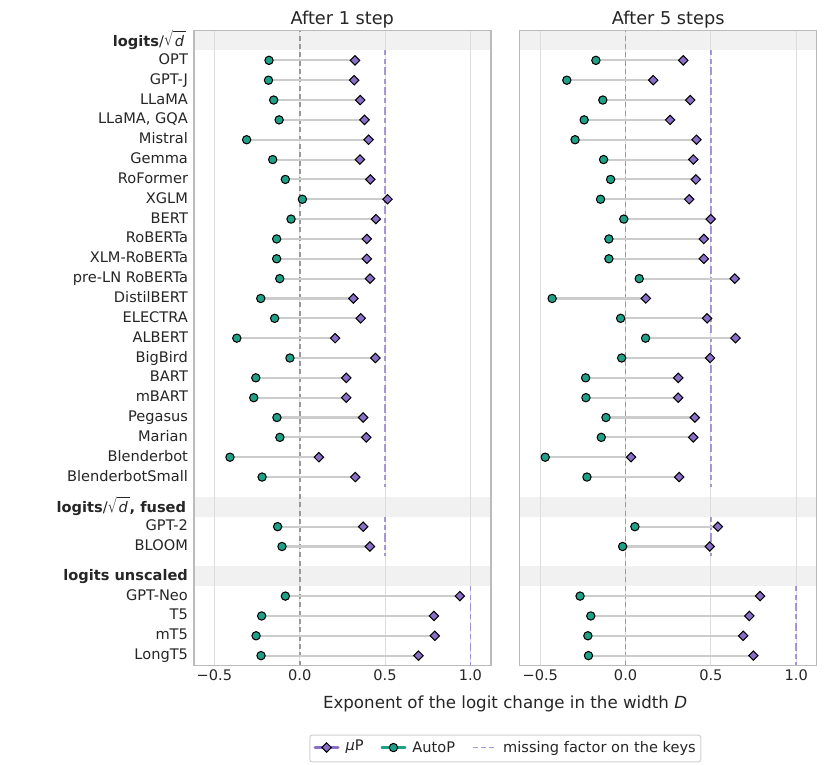}
\caption{\small\textbf{Under AutoP, the change in the attention logits is nearly constant or decreases with width for all text models with attention.} We train one block of each model with Adam at widths from $64$ to $1024$ on batches of two sequences of $16$ tokens (two seeds). We plot the exponent with which the change in the attention logits scales with width, fitted over widths from $256$ to $1024$, after one step (\textbf{Left}) and after five steps (\textbf{Right}). Under the standard \mup\ rules, the exponent exceeds the one under AutoP by about $\tfrac12$ or $1$, the missing factor on the keys, and it reaches the dashed value when the change under AutoP is constant. The grey dashed line marks an exponent of zero, i.e., a constant change. We group the models by how they scale the attention logits, and measure the cross-attention logits for encoder-decoder models.}
\label{fig:coord-all}
\end{figure}

To test these scaling rules, we train the $27$ text models with attention and LLaMA with grouped-query attention at widths from $64$ to $1024$ and measure the change in the attention logits. Under AutoP, the change is nearly constant or decreases with width, while it grows when we apply the standard \mup\ rules without accounting for how each implementation scales the logits (\Cref{fig:coord-grid,fig:coord-all}).

\begin{figure}[tbp]
\centering
\includegraphics[width=\textwidth]{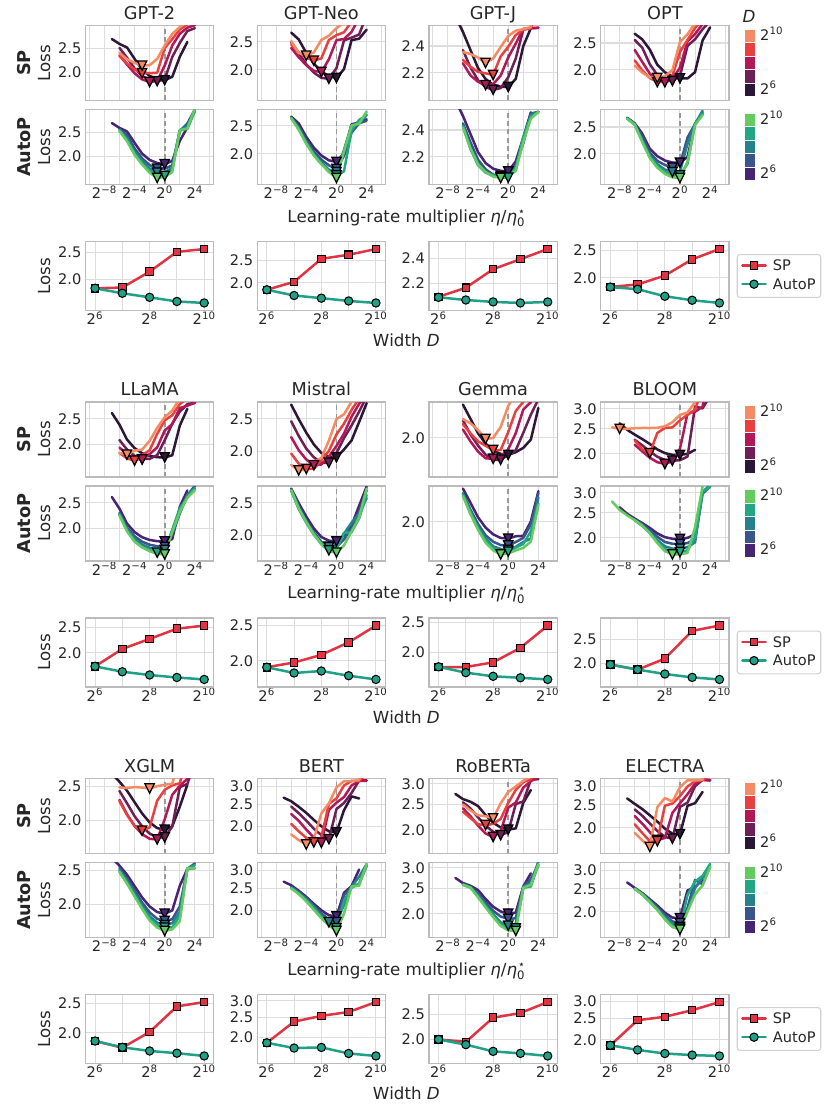}
\caption{\small\textbf{AutoP transfers the learning rate across width for twelve unmodified HuggingFace model families.} The columns train one block of twelve models as causal language models on character-level OpenWebText with Adam for $1000$ steps, over widths from $D = 2^6$ to $D = 2^{10}$ (two seeds). (\textbf{Top}) Under SP, i.e., the initialization of the library times a multiplier tuned at width $2^6$, with a single learning rate for all parameters, the optimal learning rate decreases with width. (\textbf{Middle}) Under AutoP, which scales the initialization and learning rate of each parameter from their values at width $2^6$, the optimal learning rate is nearly constant. (\textbf{Bottom}) At the base learning rate, the loss degrades with width under SP and improves under AutoP. $\blacktriangledown$ marks the optimum of each curve, and darker curves correspond to smaller widths.}
\label{fig:hf-transfer}
\end{figure}

To test whether AutoP also transfers the optimal learning rate, we train one block of twelve model families as causal language models on character-level OpenWebText with Adam, over widths from $64$ to $1024$ (\Cref{fig:hf-transfer}). For BERT, RoBERTa, and ELECTRA, we use the causal language modeling classes of the library. The default initialization of the library does not depend on width, so at width $64$ we tune a single multiplier on the initial weights and the learning rate, and both SP and AutoP start from these values. Under SP, the optimal learning rate decreases by a factor of $4$ to $32$ from width $64$ to $1024$ for eleven families, and the loss at the base learning rate degrades with width. For BLOOM at width $1024$, the loss under SP varies by less than $0.03$ over learning rates from $2^{-13}$ to $2^{-8}$, with its minimum a factor of $256$ below the base learning rate. For nine families, the best loss over all learning rates is higher at width $1024$ than at width $256$. Under AutoP, the optimal learning rate stays within a factor of two of its base value at all widths, and the loss at the base learning rate decreases from width $64$ to $1024$ for all twelve families. For one block of GPT-2, GPT-Neo, and LLaMA, we also apply the standard \mup\ rules to the unmodified code, i.e., with every key projection, or the matrix that holds the queries, keys, and values, scaled as a hidden matrix (\Cref{fig:arch}). For GPT-2, the loss at the base learning rate is higher than under AutoP by $0.01$ to $0.03$. For LLaMA, it stays within $0.02$ of the loss under AutoP up to width $512$ and is higher by $0.13$ at width $1024$, where the optimal learning rate is lower by a factor of two. For GPT-Neo, which does not scale its attention logits, the optimal learning rate decreases by a factor of four from width $64$ to $1024$. The loss at the base learning rate rises from $1.80$ at width $128$ to $2.18$ at width $1024$, compared to $1.77$ and $1.64$ under AutoP. A thirteenth family, ViT, is trained as an image classifier on CIFAR-10 over widths from $64$ to $1024$ (\Cref{fig:arch}). Its optimal learning rate decreases by a factor of eight under SP and stays within a factor of two of its base value under AutoP.

\begin{table}[tbp]
\centering
\footnotesize
\caption{\textbf{Scaling rules found by AutoP for the Flax models in the HuggingFace Transformers library.} We use one block of each model, trained with Adam, and scale the width $D$ at a fixed number of heads. AutoP finds a unique solution for each model, which agrees with \mup\ outside the attention layers up to the exact symmetries of the program and differs inside the attention layers as listed in the last column. All solutions satisfy maximal balance except for BlenderbotSmall and Marian, in which the first attention layer acts on a learned embedding table without a preceding normalization. For the BART family and Whisper, which tie the readout to the token embedding, AutoP places the corresponding factor on the gain of the decoder's last layer normalization. LLaMA with grouped-query attention has the same solution as LLaMA.}
\label{tab:hf}
\begin{tabularx}{\textwidth}{@{}>{\raggedright\arraybackslash}X >{\raggedright\arraybackslash}p{3.3cm} >{\raggedright\arraybackslash}p{5.0cm}@{}}
\toprule
\textbf{Models} & \textbf{Attention logits} & \textbf{Scaling in the attention layers} \\
\midrule
OPT, GPT-J, LLaMA, Mistral, Gemma, RoFormer, XGLM, BERT, RoBERTa, XLM-RoBERTa, pre-LN RoBERTa, DistilBERT, ELECTRA, ALBERT, BigBird, BART, mBART, Pegasus, Marian, Blenderbot, BlenderbotSmall, Whisper, ViT, BEiT, DINOv2, CLIP, Wav2Vec2 & divided by $\sqrt{d_\mathrm{head}}$ & keys a factor $D^{-1/2}$ below \mup \\ \addlinespace[3pt]
GPT-Neo, T5, mT5, LongT5 & not scaled & keys a factor $D^{-1}$ below \mup \\ \addlinespace[3pt]
GPT-2, BLOOM & divided by $\sqrt{d_\mathrm{head}}$, fused query, key, and value projection & fused projection a factor $D^{-1/4}$ below \mup, output projection $D^{1/4}$ above \\ \addlinespace[3pt]
ResNet, RegNet & (no attention) & \mup\ with the number of channels as the width \\
\bottomrule
\end{tabularx}
\end{table}

\begin{figure}[tbp]
\centering
\includegraphics[width=0.6\textwidth]{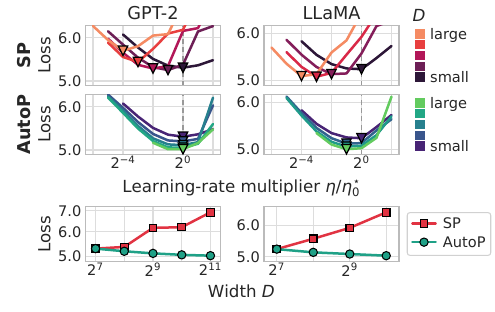}
\caption{\small\textbf{AutoP transfers the learning rate across width for four blocks of GPT-2 and LLaMA on BPE tokens.} We train the HuggingFace models on FineWeb for $4000$ steps of Adam, at widths from $2^7$ to $2^{11}$ for GPT-2 and from $2^7$ to $2^{10}$ for LLaMA (one seed). (\textbf{Top}) Under SP, the optimal learning rate decreases by a factor of $16$. (\textbf{Middle}) Under AutoP, it stays within a factor of two of the base learning rate. (\textbf{Bottom}) At the base learning rate, the loss under AutoP decreases with width, while under SP it increases. $\blacktriangledown$ marks the optimum of each curve, and darker curves correspond to smaller widths.}
\label{fig:hf-long}
\end{figure}

\paragraph{A Longer Run of Four Blocks on BPE Tokens.}
The runs above train one block on characters for $1000$ steps. To test the same rules in a setting closer to practice, we train four blocks of the HuggingFace GPT-2 with its vocabulary of $50{,}257$ BPE tokens on FineWeb \citep{penedo2024fineweb} for $4000$ steps of Adam at widths from $128$ to $2048$ (one seed, \Cref{fig:hf-long}). We use four heads, batches of $32$ sequences of $128$ tokens, and a linear warmup over the first $5\%$ of the steps followed by a cosine decay. AutoP finds the same exponents for four blocks as for one block. At width $128$, we tune the learning rate and a single multiplier on the initialization of the library, and both SP and AutoP start from these values. Under SP, the optimal learning rate decreases by a factor of $16$ from width $128$ to $2048$, and the loss at the base learning rate increases from $5.29$ to $6.92$. Under AutoP, the optimal learning rate does not shift, and the loss at the base learning rate decreases from $5.29$ to $5.02$, below the best loss of $5.68$ that SP reaches at width $2048$ with a retuned learning rate. Over three seeds at the base learning rate, the loss under AutoP varies by about $0.01$ or less at widths up to $1024$, while under SP it varies by up to $0.37$ at width $1024$. For four blocks of the HuggingFace LLaMA in the same setting at widths from $128$ to $1024$, the optimal learning rate decreases by a factor of $16$ under SP and by a factor of two under AutoP. At width $1024$, the loss at the base learning rate is $6.48$ under SP and $5.02$ under AutoP.

\paragraph{Randomly Generated Programs.}
Beyond the suite, we generate small training programs at random. For each program, AutoP must either find a unique solution or raise an error identifying the unsupported instruction, and the solution must match the known rule when one exists. For width, we generate three families of programs that should give \mup\ for the corresponding optimizer. The first consists of $1440$ MLPs that combine six activations, three normalizations, residual or non-residual architectures, biases, an output multiplier, five optimizers, and two losses. The second consists of $540$ MLPs of two depths that combine six activations and three normalizations with fifteen optimizers, including Adafactor, Lion, schedule-free AdamW \citep{defazio2024road}, Adam-atan2, and per-entry gradient clipping. The third consists of $504$ transformer blocks that vary the attention (softmax, linear with or without an output normalization, or none), the normalization of queries and keys, the MLP, the placement of the normalization, the branch multiplier, and the optimizer. Another $160$ transformers add dropout, grouped-query attention, tied embeddings, gradient-norm clipping, and weight averaging. These should give \mup\ with an output multiplier $\propto n^{-1}$ for tied embeddings, a clipping threshold that scales as the gradient norm, and an averaging rate $\propto n^0$. For depth, we generate $162$ residual networks, $144$ transformers, and $84$ residual networks trained with fourteen optimizers. The $81$ residual networks with a branch multiplier and the other two groups should give CompleteP, or Depth-\mup\ when each block contains a single matrix. For context length, $54$ programs cover four implementations of a decaying recurrence, a gated recurrent unit, linear attention, and causal attention with rotary \citep{su2021roformer}, learned, or no positional embeddings. The $42$ programs with a rate should give a rate $\propto S^{-1}$, or $\propto S$ for the scale of rotary embeddings. For batch size, $120$ programs vary the architecture and the optimizer and should give the SDE rules \citep{malladi2022sdes}, or the rule of \Cref{app:new-rules} for Adagrad. In total, we generate $3208$ programs, and whenever AutoP finds a solution for a program with a known rule, the solution matches the rule in all exponents, including Adam's $\epsilon$ and the weight decay.

The programs without a solution that satisfies maximal balance fall into three classes. In the first class, the output of the network at initialization is negligible compared to the logits, as in any parameterization that learns features \citep{yang2021infty}. This class contains residual networks without a final normalization, transformer blocks with attention applied to the embedding without a preceding normalization, and deep linear-attention networks. For these programs, AutoP finds \mup\ or CompleteP and reports the negligible terms (\Cref{app:readings}). The second class consists of $52$ linear-attention blocks in which the update to the value matrix affects the output only through the attention weights at initialization, which scale as $n^{-1/2}$, and AutoP again finds \mup\ and reports this term. The third class consists of linear attention without an output normalization, which starts at a saddle point, and one block with normalized queries and keys trained with SGD, for which AutoP finds \mup\ within a range of exponents (\Cref{app:limitations}).

\begin{table}[p]
\centering
\scriptsize
\caption{\textbf{Scaling rules that AutoP finds for the programs in the validation suite.} The rows list the programs and their rules, and the last column cites prior work with the same rule, when one exists. Optax's Adafactor scales its update by the root mean square of the parameter and follows the rule of LAMB.}
\label{tab:suite}
\begin{tabularx}{\textwidth}{@{}>{\raggedright\arraybackslash}p{3.0cm} l >{\raggedright\arraybackslash}X >{\raggedright\arraybackslash}p{3.4cm}@{}}
\toprule
\textbf{Program} & \textbf{Axis} & \textbf{Scaling rule} & \textbf{Derived in} \\
\midrule
MLP (ReLU, tanh), SGD, SignSGD, Adam & width & \mup, Adam's $\epsilon$ at the gradient entries & \citet{yang2021infty, yang2023iv, everett2024scaling} \\ \addlinespace[1.5pt]
AdamW & width & independent decay $\lambda \propto D^0$ at a fixed number of steps & \citet{wang2024set} \\ \addlinespace[1.5pt]
Muon & width & $\eta \propto (D_\mathrm{out}/D_\mathrm{in})^{1/2}$ & \citet{yang2023spectral, pethick2025training} \\ \addlinespace[1.5pt]
AdaMuon & width & $\eta \propto 1/D_\mathrm{in}$ & \citet{qiu2025hyperparameter} \\ \addlinespace[1.5pt]
Shampoo, SOAP & width & $\eta \propto (D_\mathrm{out}/D_\mathrm{in})^{1/2}$, $\epsilon$ at the preconditioner's eigenvalues for Shampoo and at the rotated gradient for SOAP & \citet{ishikawa2023parameterization, qiu2025hyperparameter} \\ \addlinespace[1.5pt]
Sharpness-aware minimization & width & \mup, radius $\rho \propto (D_\mathrm{out}/D_\mathrm{in})^{1/2}$ per layer & \citet{haas2024effective} \\ \addlinespace[1.5pt]
LoRA fine-tuning & width & Adam $\eta_A \propto 1/D$ and $\eta_B \propto D^0$ for the adapter $BA$ & \citet{hayou2024lora+} \\ \addlinespace[1.5pt]
Weight normalization, by rows or by columns & width & Adam $\eta_V \propto D^{-1/2}$, $\epsilon_V \propto D^{-3/2}$ for a hidden matrix, gains at $D^0$ (input-layer gain $\propto D^{1/2}$ by columns), and SGD $\eta_V \propto D$ & \\ \addlinespace[1.5pt]
LAMB, LARS & width & $\eta \propto D^0, D^{-1/2}, D^0$ for the input, hidden, and output layers & \\ \addlinespace[1.5pt]
Spectral normalization & width & gains at the spectral scale $(D_\mathrm{out}/D_\mathrm{in})^{1/2}$ of their layer, and the rates of weight normalization & \citet{yang2023spectral} \\ \addlinespace[1.5pt]
Weight standardization & width & gains $\propto D^{0}$ for the input layer and $\propto D^{-1/2}$ for a hidden matrix, and the rates of weight normalization & \\ \addlinespace[1.5pt]
Adam with gradient centralization or soft-capped logits & width & \mup, the cap $c$ of $c \tanh(z/c)$ at $D^0$ & \\ \addlinespace[1.5pt]
RMSprop, Adagrad, Adafactor without parameter scaling, Lion, Adam-atan2, AdaBelief, Yogi & width & \mup\ of Adam, with no $\epsilon$ to scale for Adam-atan2 & \citet{yang2023iv, everett2024scaling} \\ \addlinespace[1.5pt]
SGD with per-entry clipping & width & \mup, each threshold at the entries of its gradient & \\ \addlinespace[1.5pt]
Transformer & width & \mup, attention logits $\propto 1/d_\mathrm{head}$ & \citet{yang2021v} \\ \addlinespace[1.5pt]
Transformer & heads & \mup\ in $D$, attention logits $\propto H^0$ & \citet{yang2021v} \\ \addlinespace[1.5pt]
Convolutional network & channels & \mup & \citet{yang2021v} \\ \addlinespace[1.5pt]
Monarch, low-rank layers & factor size & factors scaled by their fan-in & \citet{qiu2024compute} \\ \addlinespace[1.5pt]
Mixture of experts & width & \mup\ with the experts as hidden layers and the router as an output layer & \citet{malasnicki2025mup} \\ \addlinespace[1.5pt]
Residual MLP, one matrix per block & depth & Depth-\mup: $\gamma \propto L^{-1/2}$ & \citet{bordelon2023depthwise, yang2023feature} \\ \addlinespace[1.5pt]
Residual MLP, transformer & depth & CompleteP: $\gamma \propto L^{-1}$, Adam $\eta \propto L^{0}$ & \citet{dey2025don} \\ \addlinespace[1.5pt]
Layerwise learning-rate decay $e^{-r(L-1-\ell)}$ & depth & CompleteP, decay rate $r \propto L^{-1}$ & \\ \addlinespace[1.5pt]
Transformer with parallel attention and MLP & depth & CompleteP & \\ \addlinespace[1.5pt]
Looped (weight-tied) stack & recurrences & $\gamma \propto R^{-1}$ & \citet{wang2026loop} (concurrent) \\ \addlinespace[1.5pt]
Linear attention & context & normalization by $1/S$ & \citet{katharopoulos2020transformers} \\ \addlinespace[1.5pt]
Transformer with RoPE & context & positions divided by $S$ & \citet{chen2023extending} \\ \addlinespace[1.5pt]
Transformer with ALiBi & context & slope $m \propto S^{-1}$ & \\ \addlinespace[1.5pt]
Selective state space model, GRU & context & step size and update gate $\propto S^{-1}$ & \\ \addlinespace[1.5pt]
Gated DeltaNet & context & decay and update rate $\propto S^{-1}$ & \\ \addlinespace[1.5pt]
Gated DeltaNet & depth & CompleteP, decay and update rate $\propto L^{0}$ & \\ \addlinespace[1.5pt]
MLP-Mixer & context & \mup\ along the token axis & \\ \addlinespace[1.5pt]
SGD, momentum, Adam, AdamW, RMSprop & batch & SGD $\eta \propto B$, Adam and RMSprop $\eta \propto \sqrt{B}$ and $\epsilon \propto B^{-1/2}$, $1 - \beta \propto B$, independent decay $\lambda \propto B$ & \citet{jastrzebski2018width, malladi2022sdes, compagnoni2025adaptive} \\ \addlinespace[1.5pt]
Muon & batch & $\eta \propto B$, $1 - \beta \propto B$ & \citet{dang2026best} (concurrent) \\ \addlinespace[1.5pt]
Adagrad & batch & $\eta \propto B^0$, $\epsilon \propto B^{-1}$ & \\ \addlinespace[1.5pt]
Adam with warmup, clipping, or an average of the weights & batch & warmup length $\propto B^{-1}$, global-norm threshold $\propto B^{-1/2}$, rate of the average $\propto B$ & \\ \addlinespace[1.5pt]
LAMB, LARS & batch & LAMB $\eta \propto B$, LARS $\eta \propto B^{1/2}$, $1 - \beta \propto B$ & \\
\bottomrule
\end{tabularx}
\end{table}

\section{Scaling Rules in Settings Without an Accepted Rule}
\label{app:new-rules}

\begin{figure}[p]
\centering
\includegraphics[width=\textwidth]{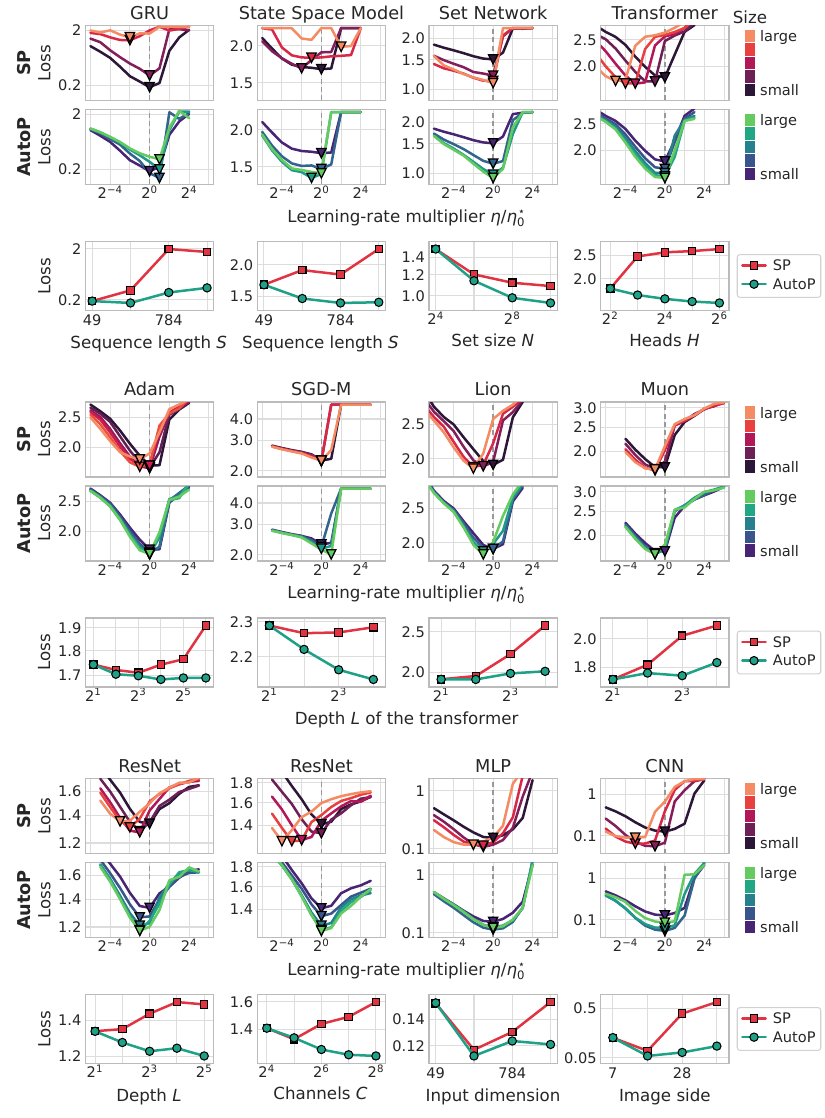}
\caption{\small\textbf{AutoP transfers the learning rate along sizes other than the width of a transformer.} The columns scale the size named below them in small models trained for $1000$ steps. The first block shows the sequence length of recurrent networks, the number of elements in a set, and the number of heads of a transformer. The second block shows the depth of the transformer under Adam, SGD with momentum (SGD-M), Lion, and Muon, and the third shows the depth, channels, and input resolution of networks trained on images. All models outside the second block are trained with Adam. (\textbf{Top}) Under SP, which fixes all hyperparameters, the optimal learning rate shifts as the size grows in most columns. (\textbf{Middle}) Under AutoP, which scales the hyperparameters from their values at the smallest size, the optimal learning rate is nearly constant. (\textbf{Bottom}) At the base learning rate, the loss under AutoP is lower than under SP at the larger sizes. $\blacktriangledown$ marks the optimum of each curve, and darker curves correspond to smaller sizes.}
\label{fig:axes-transfer}
\end{figure}

\begin{figure}[tbp]
\centering
\includegraphics[width=\textwidth]{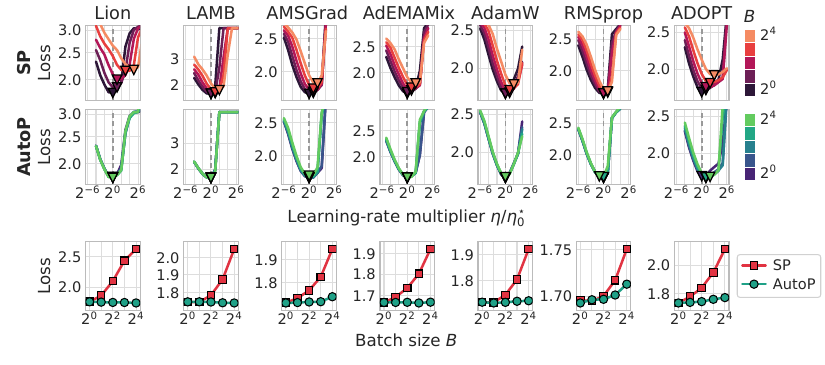}
\caption{\small\textbf{AutoP transfers the learning rate across batch size for seven Optax optimizers.} The columns train the two-block transformer of \Cref{fig:batch} at width $128$, one optimizer per column, at a fixed budget of $64{,}000$ sequences, over batch sizes from $B = 2^0$ to $B = 2^4$, below the critical batch size (four seeds). (\textbf{Top}) Under SP, which fixes all hyperparameters at their values at $B = 2^0$, the optimal learning rate increases with the batch size. (\textbf{Middle}) Under AutoP, which scales the learning rate, the rates $1 - \beta$ of the moment averages, $\epsilon$, and the weight decay, the curves nearly coincide, except for ADOPT at $B = 2^0$. (\textbf{Bottom}) At the base learning rate, the loss under AutoP is nearly constant across batch sizes, while under SP it increases. $\blacktriangledown$ marks the optimum of each curve, and darker curves correspond to smaller batch sizes.}
\label{fig:batch-transfer}
\end{figure}

\begin{figure}[tbp]
\centering
\includegraphics[width=\textwidth]{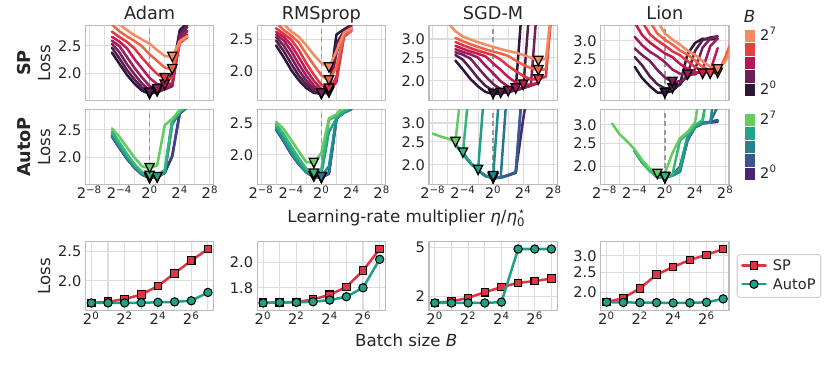}
\caption{\small\textbf{Above the critical batch size, stability limits the learning rate under both SP and AutoP.} The columns extend four sweeps of \Cref{fig:batch,fig:batch-transfer} to $B = 2^7$, with $1-\beta = 0.1$ at $B = 2^4$ for SGD with momentum (SGD-M). (\textbf{Top}) Under SP, the optimal learning rate increases with the batch size until it reaches the largest stable learning rate. (\textbf{Middle}) Under AutoP, the curves coincide up to the largest stable learning rate, which approaches the optimum as the batch size grows. (\textbf{Bottom}) At the base learning rate, the loss under AutoP is constant up to the critical batch size and increases beyond it. $\blacktriangledown$ marks the optimum of each curve, and darker curves correspond to smaller batch sizes.}
\label{fig:batch-critical}
\end{figure}

\begin{figure}[tbp]
\centering
\includegraphics[width=\textwidth]{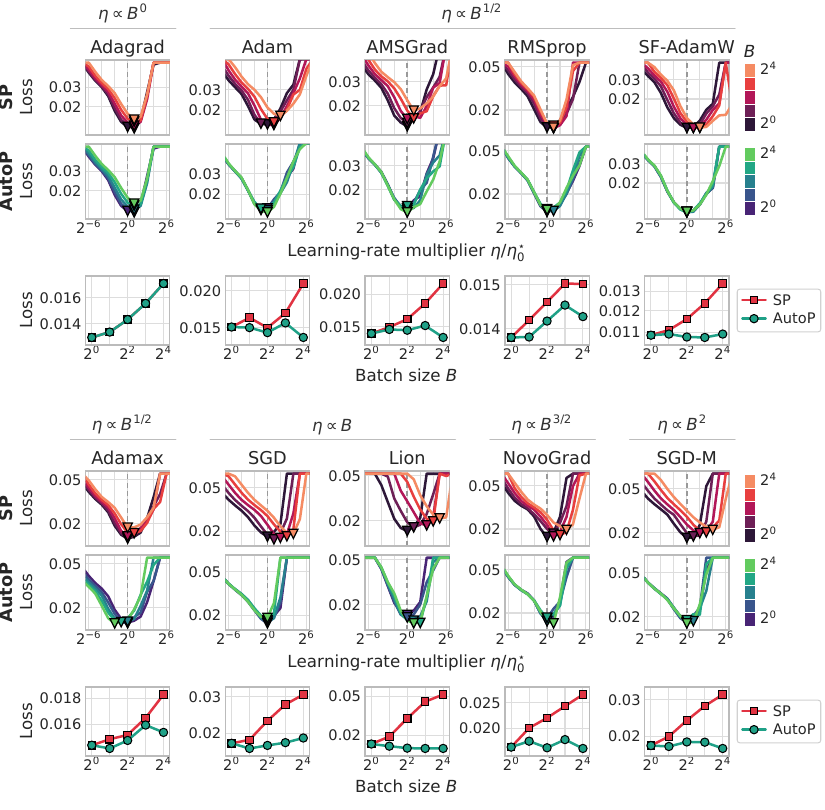}
\caption{\small\textbf{AutoP transfers the learning rate across batch size for ten optimizers with five different rules.} The columns train a three-layer MLP on a random teacher, one Optax optimizer per column, at a fixed budget of $2^{17}$ examples, over batch sizes from $B = 2^0$ to $B = 2^4$ (four seeds). The learning-rate rule found by AutoP is shown above the columns, and SGD-M denotes SGD with momentum. (\textbf{Top}) Under SP, which fixes all hyperparameters at their values at $B = 2^0$, the optimal learning rate increases with the batch size, by up to a factor of $32$. (\textbf{Middle}) Under AutoP, which scales the learning rate and the rates $1 - \beta$ of the moment averages, the curves nearly coincide, except for Adamax. (\textbf{Bottom}) We show the loss at the base learning rate at all batch sizes. For Adagrad, the Optax implementation initializes the accumulator to a constant, so no exponents satisfy maximal balance exactly, and the closest solution leaves the learning rate unchanged, in which case SP and AutoP coincide. $\blacktriangledown$ marks the optimum of each curve, and darker curves correspond to smaller batch sizes.}
\label{fig:batch-mlp}
\end{figure}

Since AutoP derives the scaling rule directly from the program, it also applies to settings without an accepted rule. In this section, we describe the settings of \Cref{fig:loops,fig:batch} and several further ones, and test the rules found by AutoP by training small models. \Cref{fig:axes-transfer} shows how the learning rate transfers along seven sizes, from the sequence length of a recurrent network to the resolution of an image. \Cref{fig:batch-transfer,fig:batch-critical,fig:batch-mlp} show how it transfers across batch size for Optax optimizers, below and above the critical batch size on a transformer and for ten optimizers on an MLP.

\paragraph{Sequence Length of Recurrent Networks.}
A gated recurrent unit (GRU) \citep{cho2014learning} and a selective state space model \citep{gu2023mamba} classify an MNIST image \citep{lecun1998gradient} that they read one pixel at a time, and we scale the sequence length from $S = 49$ to $S = 3136$ by changing the resolution of the image. Both models add an update to their state at each step, and the updates of successive steps are coherent. AutoP therefore scales the multiplier on the update gate of the GRU and on the step size of the state space model as $S^{-1}$, with all other hyperparameters unchanged. Under SP, the loss at the base learning rate at $S = 3136$ is far above its value at $S = 49$ for both models, $1.74$ compared to $0.19$ for the GRU. Under AutoP, it stays below $0.35$ for the GRU and decreases from $1.67$ to $1.42$ for the state space model.

\paragraph{Number of Elements in a Set.}
A set network \citep{zaheer2017deep} embeds each of $N$ elements with a shared MLP and sums the embeddings before a second MLP. We represent each MNIST image by $N$ points sampled from its nonzero pixels and scale $N$ from $16$ to $1024$. As in the graph network below, the sum is coherent, and AutoP scales the initialization and learning rate of the first layer after the sum as $N^{-1}$, which is equivalent to mean pooling. The optimal learning rate does not change with $N$ under SP or AutoP, while the loss at $N = 1024$ decreases from $1.09$ under SP to $0.94$ under AutoP.

\paragraph{Number of Heads at a Fixed Head Dimension.}
Our experiments in \Cref{sec:experiments} grow the width of a transformer at a fixed number of heads, so the head dimension grows with the width. In practice, the width usually grows through the number of heads $H$ at a fixed head dimension, with $D = H d_\mathrm{head}$. \citet{bordelon2024infinite} showed that the limit of infinitely many heads is distinct from the limit of infinite head dimension, with the heads remaining different from one another. AutoP distinguishes the two cases from the program: for a two-block transformer with $d_\mathrm{head} = 16$ and $H$ from $4$ to $64$, it finds \mup\ for all matrices, including the queries and the keys, with no change to the attention logits. For a growing head dimension, it instead scales the keys by an additional $D^{-1/2}$. Under this rule, the optimal learning rate is constant from $D = 64$ to $D = 1024$, while under SP it decreases by a factor of $32$.

\paragraph{Depth and Channels of a Residual Convolutional Network.}
We train a residual convolutional network \citep{he2015resnet} on CIFAR-10 \citep{krizhevsky2009learning}, with blocks of the form $x + \gamma\, \mathrm{conv}(\phi(\mathrm{conv}(\mathrm{norm}(x))))$. AutoP gives \mup\ for the number of channels and, for the number of blocks $L$, the branch multiplier $\gamma \propto L^{-1}$ with $\epsilon \propto L^{-1}$ inside the blocks, the same rule as CompleteP for the transformer. Under SP, the optimal learning rate decreases by a factor of $8$ from $2$ to $32$ blocks and by a factor of $16$ from $16$ to $256$ channels, and the best loss degrades beyond $8$ blocks. Under AutoP, the optimal learning rate is constant in the number of channels and changes by a factor of two in depth, and the best loss improves with both sizes. For the transformer of \Cref{fig:opt-transfer}, the optimal learning rate under the same rule stays within a factor of two from $2$ to $64$ blocks under Adam and from $2$ to $16$ blocks under SGD with momentum, Lion, and Muon. At all depths, the loss at the base learning rate is lower than under SP.

\begin{figure}[tbp]
\centering
\includegraphics[width=\textwidth]{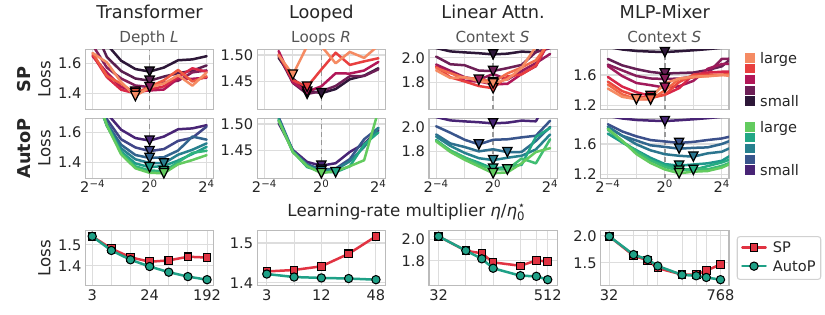}
\caption{\small\textbf{AutoP transfers the learning rate across depth, recurrence, and context length in longer runs.} We scale the depth of a transformer, the recurrences of a looped transformer, and the context length of linear attention and of an MLP-Mixer. (\textbf{Top}) Under SP, the optimal learning rate shifts or the loss degrades as the size grows. (\textbf{Middle}) Under AutoP, the base learning rate is within a factor of two of the optimum, or four for the MLP-Mixer. (\textbf{Bottom}) At the base learning rate, the loss under AutoP does not degrade with size, while under SP it stops improving or increases. $\blacktriangledown$ marks the optimum of each curve, and darker curves correspond to smaller sizes.}
\label{fig:loops-scale}
\end{figure}

\paragraph{Recurrence and Context Length.}
We run the looped transformer and linear attention of \Cref{app:exp-loops} in the short runs of this section, with the training code of the longer runs. The looped transformer applies two weight-tied blocks of width $128$ from $R = 1$ to $R = 16$ times, on batches of $64$ sequences of $64$ characters. Linear attention with three blocks of width $128$ classifies CIFAR-10 images from $S$ grayscale pixels sampled along the raster, for context lengths from $S = 32$ to $S = 512$ with batches of $128$ images and $\kappa = 0.25$ at $S = 32$. Both train for $1000$ steps of Adam with two seeds. For the looped transformer, the optimal learning rate under AutoP is the same at all $R$, and the loss at the base learning rate decreases from $2.20$ at $R = 1$ to $2.15$ at $R = 16$. Under SP, this loss increases to $2.58$ and the optimal learning rate decreases by a factor of two. For linear attention, the optimal learning rate decreases by a factor of up to four under SP and by at most a factor of two under AutoP. At $S = 512$, the loss at the base learning rate is $1.94$ under SP and $1.82$ under AutoP (\Cref{fig:loops}). For the MLP-Mixer in the same setting up to $S = 256$, the optimal learning rate under AutoP is a factor of four above the base learning rate. At $S = 256$, the loss at the base learning rate is $1.66$, compared to $1.60$ under SP. The benefit of its rule appears only at the larger context lengths of \Cref{fig:loops-scale}.

\paragraph{Branch Multiplier over Depth.}
The last two columns of \Cref{fig:loops} sweep the branch multiplier $\gamma$ itself, at the base learning rate, for the two-block transformer of \Cref{fig:opt-transfer} scaled in depth and for the residual convolutional network above. Under SP, the multiplier takes the same value at all depths, and its optimum decreases roughly as $L^{-1}$. For the transformer, the optimum halves with each doubling of the depth from $L = 2$ to $L = 32$, and for the convolutional network it decreases by a factor of $32$ over the same range. Under AutoP, which scales $\gamma \propto L^{-1}$, the optimal multiplier stays at its base value for the transformer and within a factor of two for the convolutional network.

\paragraph{Input Dimension and Image Resolution.}
An MLP classifies flattened MNIST images at resolutions from $7 \times 7$ to $56 \times 56$, so its input dimension grows from $49$ to $3136$, and a convolutional network with a dense readout of its flattened feature map is trained on the same images. In both programs, a single layer has a growing fan-in, the first layer of the MLP and the readout of the convolutional network, and AutoP scales the learning rate of that layer as the inverse of its fan-in, with its standard initialization unchanged. Under SP, the optimal learning rate decreases by a factor of four for the MLP and eight for the convolutional network, while it is constant under AutoP.

\paragraph{Batch Size for Optax Optimizers on a Transformer.}
\Cref{fig:batch} tests whether the full rules, including the rates of the moment averages, transfer the learning rate of the two-block transformer at a fixed budget of $64{,}000$ sequences, and \Cref{fig:batch-transfer} shows seven optimizers in this setting. The rules describe training below the critical batch size, where minibatch noise limits the learning rate, whereas above it the optimal learning rate is the largest stable one and does not grow with the batch size. We therefore use batch sizes from $1$ to $16$ and set the rates $1-\beta$ at $B = 1$ to $1/16$ of the Optax defaults, for which AutoP gives the defaults at $B = 16$, except for Lion's $1-\beta_1$, which reaches $0.025$. For SGD with momentum, which has no default, we use $1-\beta = 0.025$ at $B = 16$. AutoP gives Adam's SDE rules for Adam, AMSGrad, RMSprop, AdEMAMix \citep{pagliardini2024ademamix}, and ADOPT \citep{taniguchi2024adopt}, where we let the clipping bound of ADOPT count examples rather than steps, and the same rules with $\lambda \propto B^{1/2}$ for AdamW. For Optax's RMSprop, which adds $\epsilon$ inside the square root, the rule for $\epsilon$ is $\epsilon \propto B^{-1}$. AutoP gives $\eta \propto B$ for LAMB and $\eta \propto B^2$ with $1-\beta \propto B$ for SGD with momentum. For Lion, two rules satisfy maximal balance on this program, $\eta \propto B^{1/2}$ with $1-\beta_1$ fixed and $\eta \propto B$ with $1-\beta_1 \propto B^{1/2}$, and we use the second, which is the learning-rate rule that AutoP finds on the MLP of \Cref{fig:batch-mlp}. Under SP, the optimal learning rate increases with the batch size, by a factor of $32$ for Lion and for SGD with momentum, and the loss at the base learning rate degrades. Under AutoP, the loss curves nearly coincide across batch sizes, and the loss at the base learning rate stays constant from $B = 1$ to $B = 16$. The exception is ADOPT, where the optimal learning rate under AutoP increases by a factor of four over this range and by a factor of two from $B = 2$. ADOPT clips each gradient after normalizing it and before averaging, and at $B = 1$ this gradient comes from a single example and is far from Gaussian, whereas AutoP models the minibatch noise as Gaussian (\Cref{app:limitations}).

\paragraph{Batch Size for Muon.}
The fourth and sixth columns of \Cref{fig:batch} use the training code of the longer runs (\Cref{app:exp-details}) with two blocks at width $128$ and Muon on all weight matrices. They train at the same budget of $64{,}000$ sequences of $64$ characters, with $1-\beta = 0.05/16$ at $B = 1$ (two seeds). AutoP gives $\eta \propto B$ and $1-\beta \propto B$ (\Cref{app:exp-batch}), which concurrent work studies as an SDE scaling candidate for Muon \citep{dang2026best}, and under this rule the optimal learning rate does not shift and the loss at the base learning rate stays at $1.77$. Under SP, the optimal learning rate increases by a factor of four from $B = 1$ to $B = 16$ and the loss at the base learning rate increases from $1.77$ to $2.33$. For the momentum rate, the optimum under SP increases by a factor of two and the loss at the base value increases to $2.27$, while under AutoP the optimum does not shift and the loss stays at $1.76$.

\begin{figure}[tbp]
\centering
\includegraphics[width=0.618\textwidth]{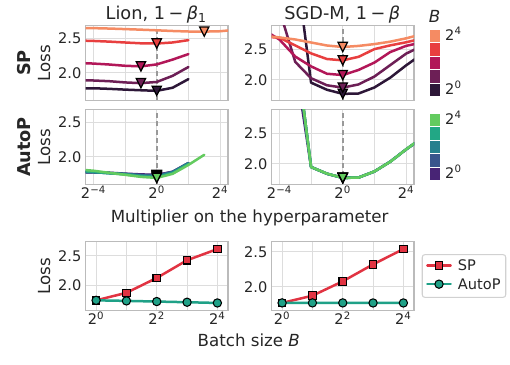}
\caption{\small\textbf{AutoP transfers the moment rates of Lion and SGD with momentum across batch size.} The columns vary one moment rate of Lion or of SGD with momentum (SGD-M) in the setting of \Cref{fig:batch-transfer}, at the base learning rate. (\textbf{Top}) Under SP, the best loss increases with the batch size. (\textbf{Middle}) Under AutoP, which scales $1-\beta_1 \propto B^{1/2}$ for Lion and $1-\beta \propto B$ for SGD-M, the optimum does not shift and the curves coincide. (\textbf{Bottom}) At the base value, the loss under AutoP stays flat as the batch size grows, while under SP it increases. $\blacktriangledown$ marks the optimum of each curve, and darker curves correspond to smaller batch sizes.}
\label{fig:batch-hp}
\end{figure}

\paragraph{Weight Decay and Moment Rates Below the Critical Batch Size.}
We also sweep the hyperparameters other than the learning rate, one at a time at the base learning rate, in the setting of \Cref{fig:batch-transfer}. For Lion's $1-\beta_2$, the optimum under SP increases by a factor of $8$ from $B = 1$ to $B = 16$ and the best loss increases from $1.74$ to $2.33$, while under AutoP the optimum does not shift and the curves coincide near it (\Cref{fig:batch}). For Lion's $1-\beta_1$ and SGD's momentum rate, the curves under AutoP also coincide, while under SP the best loss increases from $1.78$ to $2.60$ and from $1.80$ to $2.54$ (\Cref{fig:batch-hp}). When each step samples new sequences, AdamW's loss at $B = 1$ has no interior optimum in the weight decay or the moment rates: it changes by less than $0.01$ over a factor of $2^{10}$ in $1-\beta_2$ and is flat once $1-\beta_1$ exceeds $0.1/16$.

To test the weight decay where it has an interior optimum, we train AdamW on a fixed set of $4096$ sequences with a budget of $256{,}000$ sequences, i.e., about $62$ passes. At $B = 1$, a weight decay of $0.1$ gives a validation loss of $1.89$, compared to $3.43$ for a weight decay $32$ times smaller and $2.83$ for one $16$ times larger. Since Optax's AdamW multiplies the weight decay by the learning rate, AutoP scales it as $B^{1/2}$, and the optimal weight decay then does not shift, with nearly the same loss curve at all batch sizes. Under SP, the optimal weight decay increases by a factor of $8$ from $B = 1$ to $B = 16$, and the loss at the base weight decay increases from $1.89$ to $2.91$ (\Cref{fig:batch}). When we instead tune at $B = 16$ and scale up to $B = 512$ on the same training set, the curves under AutoP coincide up to $B = 64$. At larger batch sizes, the optimal weight decay is below the rule's value by a factor of two at $B = 128$ and $256$ and by a factor of four at $B = 512$. At $B = 512$, the best loss is lower under AutoP than under SP ($1.96$ compared to $2.33$), while the loss at the base weight decay is higher ($2.59$ compared to $2.33$).

\begin{figure}[tbp]
\centering
\includegraphics[width=0.618\textwidth]{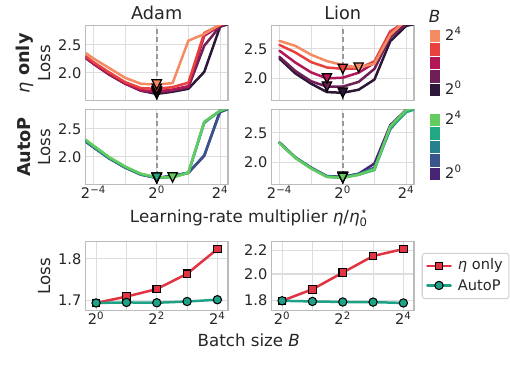}
\caption{\small\textbf{When only the learning rate is scaled, the loss at the base learning rate increases with the batch size.} (\textbf{Top}) The learning rate follows the rule found by AutoP, $\eta \propto B^{1/2}$ for Adam and $\eta \propto B$ for Lion, while the moment rates and $\epsilon$ keep their values at $B = 2^0$. (\textbf{Middle}) Under the full rule found by AutoP, the curves coincide. (\textbf{Bottom}) At the base learning rate, the loss increases with the batch size when only the learning rate is scaled and stays flat under the full rule. $\blacktriangledown$ marks the optimum of each curve, and darker curves correspond to smaller batch sizes.}
\label{fig:batch-lr-only}
\end{figure}

\paragraph{The Learning-Rate Rule Alone.}
A common practice scales only the learning rate with the batch size. \Cref{fig:batch-lr-only} applies the learning-rate rule found by AutoP while keeping the moment rates and $\epsilon$ at their values at $B = 1$. For Adam, the best loss then increases from $1.69$ at $B = 1$ to $1.82$ at $B = 16$, and for Lion from $1.80$ to $2.17$, while under the full rule it stays constant. The rules for the moment rates are therefore needed for the learning rate to transfer.

\begin{figure}[tbp]
\centering
\includegraphics[width=\textwidth]{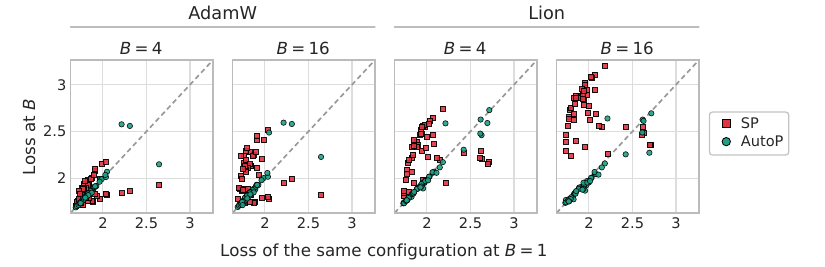}
\caption{\small\textbf{Random configurations of all hyperparameters transfer across batch size under AutoP.} The points are $48$ configurations of AdamW or Lion on the two-block transformer of \Cref{fig:batch}, drawn at random around the hyperparameters at $B = 1$, and show the loss at a larger batch size against the loss at $B = 1$ (two seeds). Under AutoP, the points lie on the diagonal, i.e., a configuration reaches the same loss at both batch sizes, with exceptions mostly at the largest learning rates. Under SP, the loss of a configuration at $B = 1$ does not predict its loss at $B = 16$.}
\label{fig:batch-configs}
\end{figure}

\paragraph{Random Configurations of All Hyperparameters.}
Since the sweeps above vary one hyperparameter at a time, we also test whether the rules transfer all hyperparameters jointly. We draw $48$ random configurations of AdamW and of Lion around their hyperparameters at $B = 1$ in \Cref{fig:batch-transfer} and train them at $B = 1$, $4$, and $16$ (\Cref{fig:batch-configs}). The learning rate is log-uniform over a factor of $2^6$, and the multipliers on the other hyperparameters are log-uniform over a factor of $2^4$ for the moment rates, $2^6$ for the weight decay, and $2^{16}$ for $\epsilon$. Under AutoP, a configuration reaches nearly the same loss at all three batch sizes. From $B = 1$ to $B = 16$, the loss changes by less than $0.05$ for $44$ of the $48$ configurations of AdamW and for $41$ of Lion, and the rank correlation between the two losses is $0.99$ and $0.98$. Most of the remaining configurations have learning rates among the largest in the sample. Under SP, the loss changes by less than $0.05$ for three configurations of AdamW and one of Lion, the rank correlation is $0.10$ and $0.04$, and the best configuration of Lion at $B = 1$ gives a loss of $2.39$ at $B = 16$, compared to $1.74$ under AutoP. A search over hyperparameters at a small batch size therefore carries over to a larger one only under AutoP.

\paragraph{Above the Critical Batch Size.}
\Cref{fig:batch-critical} extends four sweeps of \Cref{fig:batch,fig:batch-transfer} to $B = 128$, where under AutoP the curves keep coinciding at small learning rates, while the largest stable learning rate decreases relative to the base learning rate as the batch size grows. Once it reaches the optimum, the loss at the base learning rate increases under AutoP as well. This occurs near $B = 128$ for Adam and Lion, $B = 32$ for RMSprop, and $B = 16$ for SGD with momentum. The critical batch size therefore depends on the optimizer and on its moment rates. Under the rule for SGD with momentum, the learning rate grows as $B^2$ while the largest stable learning rate is nearly independent of the batch size, so a smaller rate $1-\beta$ raises the critical batch size. \Cref{fig:batch-critical} uses $1-\beta = 0.1$ at $B = 16$, and with the rate $1-\beta = 0.025$ of \Cref{fig:batch} the curves coincide up to $B = 16$.

\paragraph{Batch Size for Ten Optax Optimizers on an MLP.}
\label{app:exp-batch-opts}
The SDE rules have been derived for SGD and Adam, and most other optimizers have no accepted batch-size rule. We apply AutoP to the Optax implementations \citep{deepmind2020jax} of ten optimizers, with the moment averages parameterized by their rates $r = 1 - \beta$, and test the rules on an MLP at a fixed number of examples (\Cref{fig:batch-mlp}). The learning-rate rules range from $\eta \propto B^0$ for Adagrad \citep{duchi2011adaptive}, which accumulates the squared gradients over all of training, to $B^{1/2}$ for Adam, AMSGrad \citep{reddi2018convergence}, RMSprop \citep{hinton2012rmsprop}, Adamax \citep{kingma2015adam}, and schedule-free AdamW \citep{defazio2024road}, $B$ for SGD and Lion \citep{chen2023symbolic}, $B^{3/2}$ for NovoGrad \citep{ginsburg2019stochastic}, and $B^2$ for SGD with momentum. The exponent for SGD with momentum differs from the linear rule of SGD because the Optax implementation accumulates the momentum as $m \leftarrow \beta m + u$ without the factor $1-\beta$, so the momentum sums $\Theta(B^{-1})$ updates and the learning rate compensates with an additional factor of $B$. NovoGrad accumulates its normalized gradients in the same way, which adds a factor of $B$ to the rule of Adam. Under SP, the optimal learning rate increases from $B = 1$ to $B = 16$ by a factor of $2$ to $4$ for Adam, AMSGrad, RMSprop, and schedule-free AdamW, $8$ for NovoGrad, $16$ for SGD with and without momentum, and $32$ for Lion. Under AutoP, the loss curves nearly coincide across batch sizes for these optimizers, with the optimal learning rate within a factor of two, or four for Lion at $B = 8$. For Adagrad, AutoP leaves the learning rate unchanged, and the optimum changes by a factor of two. The exception is Adamax, which normalizes by a running maximum of $|g|$, and its optimal learning rate under AutoP decreases by a factor of four. AutoP models the sources of randomness as Gaussian and estimates this maximum by the typical scale of $|g|$, while the gradients of individual examples are heavy-tailed and the maximum decreases nearly as $B^{-1}$, as we show below.

We train a three-layer MLP with ReLU activations, input dimension $16$, and width $128$ on a fixed teacher, a one-hidden-layer network with $64$ tanh units, using standard Gaussian inputs sampled at each step and the squared loss, and evaluate the loss on $4096$ held-out inputs. With a budget of $2^{17}$ examples, training takes $T = 2^{17}/B$ steps, and we use batch sizes up to $16$ because at $B = 32$ the scaled learning rate of SGD exceeds the largest stable one. At $B = 1$, the rates are $1-\beta_1 = 0.01/8$ and $1-\beta_2 = 0.001/8$, and AutoP scales both in proportion to $B$. There are two exceptions: for Lion, AutoP allows any scaling $1-\beta_1 \propto B^{a}$ with $a \geq \tfrac12$ and we use $1-\beta_1 = 0.1\, (B/8)^{1/2}$, and for schedule-free AdamW, AutoP does not scale the interpolation weight and we use $\beta_1 = 0.9$. We sweep the learning rate over powers of two, set $\epsilon = 10^{-12}$, which is small enough to have no effect, use no weight decay, and evaluate schedule-free AdamW at its averaged iterate. For schedule-free AdamW, we apply AutoP to an equivalent implementation that stores the averaged iterate explicitly, whereas the Optax implementation recovers it from the other two sequences at each step.

\paragraph{Running Maximum in Adamax.}
To understand the deviation for Adamax, we take the MLP after $2^{12}$ steps of Adam at $B = 8$ and sample $K = 8000/B$ independent minibatch gradients, where $K$ is the number of steps over which Adamax's running maximum averages for $1-\beta_2 = 0.001\, B/8$. The root mean square of the gradient noise scales as $B^{-0.50}$, which is the scale assumed by AutoP, while the maximum of $|g|$ over the $K$ samples scales as $B^{-0.97}$, and as $B^{-0.79}$ at initialization. For comparison, Gaussian noise of the same variance gives $B^{-0.58}$, due to the additional factor $\sqrt{2 \log K}$ in the maximum. For the update $\eta\, m/u$ to follow the SDE rule, the learning rate must therefore scale as $B^{0.03}$ at this point of training and as $B^{0.21}$ at initialization, rather than as $B^{1/2}$, which is consistent with the lower optimal learning rate under AutoP in \Cref{fig:batch-mlp}.

\paragraph{Number of Nodes in a Graph Network.}
We consider a graph network that classifies the nodes of a dense stochastic block model using two rounds of sum aggregation, $h_i \leftarrow \phi(W_s h_i + W_m \sum_{j} A_{ij} h_j)$, where $A$ is the adjacency matrix, and scale the number of nodes $N$ at a fixed width. Since the degree of a node grows as $N$ and the messages from its neighbors share a mean, the sum over neighbors is coherent. Under Adam, AutoP therefore scales the initialization and learning rate of the message weights $W_m$ as $N^{-1}$, which is equivalent to mean aggregation. The result is the same whether the adjacency matrix is a constant in the program or part of the data. At the base learning rate, tuned at $64$ nodes, the classification error on a new graph under AutoP is no larger than its value at $64$ nodes up to $4096$ nodes, while under SP it increases sharply beyond $512$ nodes.

\paragraph{Number of Experts in a Mixture of Experts.}
We replace the hidden layer of a small regression network with a residual mixture of $E$ expert MLPs with soft routing and scale $E$ at a fixed width. The output of each expert is multiplied by its gate, which scales as $1/E$, and the same factor appears in its gradient and in the gradient of the router. Under Adam, which normalizes each entry of the update, AutoP therefore leaves all learning rates and initializations unchanged and scales $\epsilon \propto E^{-1}$ for the router and the experts. Under SGD with momentum, it instead scales the learning rates of both as $E$. In a sweep with SGD from $E = 4$ to $E = 128$, the loss at the base learning rate, tuned at $E = 4$, decreases slightly under AutoP, while it nearly triples under SP.

\paragraph{Weight Decay of AdamW.}
We treat each parameter's weight decay $\lambda$ in the Optax implementation of AdamW, which multiplies the weight decay by the learning rate, as a hyperparameter. For width, AutoP gives \mup\ with $\lambda \propto 1/\eta$ for each parameter. For batch size at a fixed number of examples, it gives Adam's SDE rules with $\lambda \propto B^{1/2}$, i.e., $\eta \lambda \propto B$. In both cases, the timescale $1/(\eta\lambda)$ of AdamW's exponential moving average of updates is a constant fraction of training, consistent with the rule that \citet{wang2024set} and \citet{bergsma2025power} found empirically. Here the rule follows from applying maximal balance to the implicit exponential of the weight decay (\Cref{sec:method:principle}).

\paragraph{Contrastive Temperature Across Batch Size.}
In a symmetric InfoNCE loss \citep{oord2018representation}, as used by CLIP and SimCLR, the batch size determines both the number of examples averaged in the loss and the number of negatives in each softmax. For batch size at a fixed number of examples, AutoP gives Adam's SDE rules and a temperature $\tau \propto B^0$. Intuitively, the softmax over $B$ candidates is an average over the negatives that converges at a fixed temperature, up to an offset $\log B$ that does not affect the gradient. In a sweep of $\tau$ at batch sizes from $16$ to $256$, with Adam's hyperparameters scaled according to AutoP, the retrieval accuracy as a function of $\tau$ is nearly identical across batch sizes.

\paragraph{Adagrad Across Batch Size.}
Adagrad has no accepted rule for the batch size, and AutoP finds one that transfers the learning rate. Adagrad accumulates the squared gradient over all $T \propto B^{-1}$ steps at a fixed number of examples, so when the minibatch noise dominates the gradient, the accumulator grows as $B^{-2}$, and the update divides the gradient by its square root. AutoP therefore gives a learning rate independent of $B$ and $\epsilon \propto B^{-1}$, matching the scale of the square root of the accumulator. We test this rule on a three-layer MLP trained on a teacher with label noise at a fixed number of $4096$ examples, with $B$ from $64$ to $2$ and three seeds. Under this rule, neither the final loss nor the total update to the hidden matrix shows a trend with $B$, whereas under Adam's square-root rule the update to the hidden matrix decreases as $B$ decreases.

\paragraph{Noise Injected During Training.}
A program can sample noise inside the training loop, and AutoP treats such noise as an additional source of randomness. Noise that is resampled at each step is independent of the weight updates computed before it, so its product with the updates is an incoherent sum, whereas noise that is reused across steps is treated like data. For an MLP with Gaussian noise $h + \sigma \xi$ added to a hidden layer, AutoP gives \mup\ with $\sigma \propto D^0$, i.e., the noise has the same scale as the activations. Differentially private SGD \citep{abadi2016deep} clips per-example gradients and adds Gaussian noise with multiplier $\sigma$ to their sum at each step. For batch size, AutoP gives the SDE rules of the underlying optimizer and $\sigma \propto B^{1/2}$, under which the added noise has the same scale $B^{-1/2}$ as the minibatch noise in the averaged gradient. We find that training with SGD, SGD with momentum, and Adam under these rules gives a loss that shows no trend with the batch size.

\paragraph{Sizes with Little or No Benefit.}
For some sizes, SP and AutoP give similar results in the short runs of this section. For the bottleneck dimension of an autoencoder, the optimal learning rate stays within a factor of two of its base value under SP and a factor of four under AutoP, and the best losses differ by less than $0.01$ at all sizes. For the head dimension of a transformer at a fixed width, the optimal learning rate decreases by a factor of four under SP and stays fixed under AutoP. The losses differ by more than $0.01$ only at the largest head dimension of $256$ (\Cref{fig:loops}). For the hidden size of a GRU, the optimal learning rate stays within a factor of two under AutoP, while under SP it decreases by a factor of $16$. The best loss over all learning rates is nevertheless lower under SP at all sizes, e.g., $0.16$ compared to $0.20$ at the largest.

\section{Initial Weights, Unsatisfiable Programs, and Reparameterized Weights}
\label{app:readings}

\paragraph{Products of Initial Weights.}
Maximal balance also applies to terms that are products of initial weights, such as the term $(W_{Q,0}\, x) \cdot (W_{K,0}\, x)$ in the attention logits, where $x$ is the input to the attention layer after training. Training correlates $x$ with the initial weights, so at the steady state this term is a coherent sum over $d_\mathrm{head}$, like the product $\Delta q \cdot \Delta k$ of the updates. When all terms of the logits are required to be $\Theta(1)$ at the exponential, maximal balance selects the $1/d_\mathrm{head}$ scaling of \mup\ \citep{yang2021v}.

\paragraph{Programs Where Not All Terms Can Balance.}
For some programs, no choice of exponents satisfies maximal balance for all terms. For example, in a residual network without a final normalization, the skip path carries the product of the initial embedding and the initial readout to the logits. This term must vanish relative to the contribution of the updates, since the readout is initialized at the scale that feature learning requires \citep{yang2021infty}. In this case, AutoP finds the exponents under which no term exceeds its scale, as few terms as possible are negligible, and those terms are negligible by the smallest possible factors, where terms that consist only of initial weights are neglected before all others. This procedure reduces to~\eqref{eq:balance} when maximal balance can be satisfied. We never allow a term to exceed the scale of a transcendental instruction, since this causes the network to diverge and can always be avoided by decreasing the exponents. We neglect terms that consist only of initial weights first since these terms must vanish under feature learning, whereas the other terms reflect the effect of training. Without this priority, minimizing the total violation can distribute the single unavoidable violation over terms that involve updates. For example, for a residual block with a SwiGLU branch trained with Adam, it prefers a solution in which the update to the embedding is a factor $D^{-1/4}$ too small over \mup. A weaker condition, which only requires all parameters, updates, and inputs to appear in at least one term of the right scale at the input of a nonlinear instruction, is insufficient. It allows a residual branch to dominate the residual stream, since the two share the same factors, and for linear attention it accepts a solution without the $1/S$ normalization and with a readout that is a factor $S^{-1}$ smaller.

\paragraph{Reparameterized Weights.}
Some programs compute the weight applied to the data as a function of other parameters. For example, weight normalization uses $W_i = g_i\, V_i / \lVert V_i \rVert$ for each row $i$ \citep{salimans2016weight}, and LAMB scales the update of each weight by the ratio between the norm of the weight and the norm of the update \citep{you2020large}. We treat the resulting weight as a parameter, with its initial value and its update as separate terms where it is applied to the data. We do not apply maximal balance inside the homogeneous instructions that compute it, such as a norm, its reciprocal, or a product with a gain. Maximal balance inside the norm would be too restrictive, since under \mup\ the update of a hidden matrix is smaller than its initial value by a factor $D^{-1/2}$ in Frobenius norm, while its effect on the activations is $\Theta(1)$ \citep{yang2023spectral}. The scale of $V$ is then an exact symmetry, which we leave unchanged from the original program. For both examples, AutoP finds the same exponents as a derivation for the effective weight.

\section{Limitations}
\label{app:limitations}

The main limitation of AutoP is that it applies to scaling axes that leave the data unchanged, such as width, depth, and batch size at a fixed number of training tokens. It therefore does not determine how hyperparameters should change with the number of training tokens. Similarly, its rules for context length assume that the statistics of the data do not change with the context length, as when the same images are processed at a higher resolution, which need not hold for text, where longer contexts contain longer-range dependencies. AutoP determines the exponents in the limit of large sizes and does not capture finite-size effects, which can shift the optimal hyperparameters of matrix-preconditioned optimizers at realistic widths \citep{qiu2025hyperparameter}. Like the SDE analysis, our batch-size rules assume that minibatch noise dominates the gradient and that the moment averages span many steps, and the optimum of Adam's momentum at batch sizes from $16$ to $512$ violates the second assumption (\Cref{app:exp-batch}).

There are also two situations that exponents alone cannot resolve, which AutoP detects and reports. First, a program can start at a saddle point, where each update is small only because the other updates are small. The main example is linear attention without an output normalization. Its attention weights scale as $n^{-1/2}$ at initialization, so all gradients in the block are initially a factor $n^{-1/2}$ smaller than after training. Training escapes the saddle only after a number of steps that grows as $\log n$, whereas AutoP evaluates the principle after a number of steps independent of $n$. With an output normalization, as in recent linear-attention architectures \citep{yang2024gated}, there is no saddle and AutoP finds \mup. Second, a coherent sum with a small prefactor dominates an incoherent sum asymptotically but can be smaller at practical sizes, and AutoP gives the asymptotic rule. An example is linear attention with normalized queries and keys trained with SGD, where the alignment between the first update and the subsequent backward signal has a cosine of only about $0.07$ at all widths we measured. For this program, AutoP finds \mup\ within a range of exponents.

Finally, AutoP models all sources of randomness as Gaussian, so it estimates a maximum over many samples by their typical scale, which is inaccurate for heavy-tailed gradients (\Cref{app:exp-batch-opts}). AutoP also does not determine the optimal strength of a regularizer, such as a dropout rate or the scale of injected noise. It only requires the regularizer to have a non-vanishing effect, while the strength that generalizes best is beyond the scope of the principle. Some programs are not supported by our implementation, in which case AutoP raises an error identifying the unsupported instruction. Examples include Kronecker-factored layers, networks in which each layer replaces the residual stream rather than adding to it, such as post-normalization blocks scaled in depth, and top-$k$ routing over a growing number of experts, which produces sparse gradients. Natural extensions of the formulation include finite-size corrections and additional scaling axes such as the training horizon.

\section{Depth: Depth-\mup\ and CompleteP}
\label{app:depth}

In this section, we provide details on how the principle of \Cref{sec:method:principle} determines the depth scaling of residual networks, as summarized in \Cref{sec:method:examples}. We show that maximal balance selects either Depth-\mup\ or CompleteP \citep{bordelon2023depthwise, yang2023feature, dey2025don} depending on the structure of the residual block. We write the branch multiplier as $\gamma \propto L^{s_\gamma}$, where Depth-\mup\ corresponds to $s_\gamma = -\tfrac12$ and CompleteP to $s_\gamma = -1$. For each value of $s_\gamma$, we set the remaining exponents according to the corresponding depth scaling, i.e., the block learning rate scales as $L^{-1-s_\gamma}$ under Adam and as $L^{-1-2s_\gamma}$ under SGD, and we evaluate the principle at the steady state of training.

\paragraph{Blocks with a Single Weight Matrix.}
For a residual network with blocks $h_{\ell+1} = h_\ell + \gamma\, W_\ell\, \phi(\mathrm{LN}(h_\ell))$, where $\mathrm{LN}$ is a layer normalization, only Depth-\mup\ satisfies the principle. At initialization, each branch is odd in its weights, so the branches add incoherently and contribute $\gamma\sqrt{L}$ to the residual stream, while after training their updates add coherently. For $s_\gamma = -1$, the initial branches contribute only a fraction $L^{-1/2}$ of the residual stream at the normalization of the next block, violating maximal balance. This corresponds to the loss of feature diversity by which \citet{yang2023feature} exclude $s_\gamma = -1$ for blocks of this form. A change of $\tfrac12$ in $s_\gamma$ or in any other single exponent from Depth-\mup\ violates maximal balance.

\paragraph{Blocks with a Hidden Layer.}
When each block contains a hidden layer, as in $h_{\ell+1} = h_\ell + \gamma\, W_{2,\ell}\, \phi(W_{1,\ell}\, \mathrm{LN}(h_\ell))$ and in transformers, all $s_\gamma \in [-1, -\tfrac12]$ are stable, but only CompleteP satisfies maximal balance. At $s_\gamma = -1$, the branches again sum to a fraction $L^{-1/2}$ of the residual stream at initialization. At the steady state, however, the term $W_{2,\ell}^{(0)}\, \phi(W_{1,\ell}\, \mathrm{LN}(h_\ell))$ contains the trained hidden activations, which the update of $W_{1,\ell}$ aligns with $W_{2,\ell}^{(0)}$, so these terms add coherently across layers and are $\Theta(1)$ (\Cref{app:readings}). Training changes the block weights by a fraction $L^{-1-s_\gamma}$ of their initial values. For $s_\gamma > -1$, the update $\Delta W_{1,\ell}\, \mathrm{LN}(h_\ell)$ is therefore negligible compared to the initial term $W_{1,\ell}^{(0)}\, \mathrm{LN}(h_\ell)$ at the activation $\phi$ inside the block. Similarly, in a transformer, the products of the updates to the query and key weights and to the value and output weights are negligible compared to the other terms of the attention logits and of the residual stream. This is the lazy learning within each block that motivated CompleteP \citep{dey2025don}, which maximal balance excludes for all $s_\gamma > -1$. We verify these results on the residual network above and on transformers trained with SGD, SignSGD, and Adam. The exponents $s_\gamma = -\tfrac12$ and $s_\gamma = -\tfrac34$ violate maximal balance by factors of $L^{-1/2}$ and $L^{-1/4}$, respectively, CompleteP satisfies maximal balance, and a change of $\tfrac12$ in any single exponent from CompleteP violates it.

\section{Experimental Details}
\label{app:exp-main}

\paragraph{Summary of the Transfer Experiments.}
\label{app:summary}
\Cref{tab:transfer} lists the shift of the optimum and the cost of transfer for all $37$ panels of \Cref{fig:arch,fig:opt,fig:loops,fig:batch}. Under AutoP, the optimum stays within one octave, i.e., a factor of two, of the base value in all $37$ panels. The cost of transfer under AutoP exceeds $0.05$ in three panels, namely Shampoo at width $2^{10}$ ($0.28$), the sequence length of the GRU ($0.07$), and the depth of the ResNet ($0.06$). Under SP, the optimum stays within one octave in five panels. In all $37$ panels, the largest size reaches a lower loss at the base value under AutoP than under SP. In $30$ of them, this loss under AutoP is also no higher than the best loss of SP over its sweep, in six it is higher by less than $0.005$, and for Shampoo it is higher by $0.16$.

\begin{table}[tbp]
\centering
\scriptsize
\caption{\textbf{Shift of the optimum and cost of transfer for all panels of \Cref{fig:arch,fig:opt,fig:loops,fig:batch}.} The base value of the swept hyperparameter is its optimum at the smallest size, and each panel plots the loss against a multiplier on the base value. The shift is the optimal multiplier at a larger size in octaves, i.e., factors of two, and we list the shift of largest magnitude over the sizes. The cost of transfer is the loss at the base value minus the best loss at the same size, and we list the largest cost over the sizes. The last three columns give, at the largest size, the loss at the base value under SP, the best loss of SP over its sweep, i.e., with the swept hyperparameter retuned, and the loss at the base value under AutoP.}
\label{tab:transfer}
\begin{tabular}{@{}llllrr*{5}{D{.}{.}{1.3}}@{}}
\toprule
 & & & & \multicolumn{2}{c}{Shift (octaves)} & \multicolumn{2}{c}{Cost} & \multicolumn{3}{c}{Loss at largest size} \\
\cmidrule(lr){5-6}\cmidrule(lr){7-8}\cmidrule(l){9-11}
Figure & Panel & Size or rule & Sizes & SP & AutoP & \multicolumn{1}{c}{SP} & \multicolumn{1}{c}{AutoP} & \multicolumn{1}{c}{SP} & \multicolumn{1}{c}{SP, retuned} & \multicolumn{1}{c}{AutoP} \\
\midrule
\ref{fig:arch} & Transformer & Width $D$ & $2^{6}$ to $2^{10}$ & $-5$ & $0$ & 1.07 & 0.000 & 2.84 & 1.77 & 1.58 \\
 & ResNet & Width $D$ & $2^{4}$ to $2^{8}$ & $-4$ & $0$ & 0.322 & 0.000 & 1.60 & 1.27 & 1.23 \\
 & ViT & Width $D$ & $2^{6}$ to $2^{10}$ & $-3$ & $-1$ & 0.565 & 0.006 & 1.91 & 1.35 & 1.32 \\
 & GPT-2 & Width $D$ & $2^{6}$ to $2^{10}$ & $-3$ & $-1$ & 0.526 & 0.012 & 2.56 & 2.13 & 1.64 \\
 & GPT-Neo & Width $D$ & $2^{6}$ to $2^{10}$ & $-4$ & $0$ & 0.577 & 0.000 & 2.79 & 2.24 & 1.64 \\
 & LLaMA & Width $D$ & $2^{6}$ to $2^{10}$ & $-5$ & $-1$ & 0.737 & 0.003 & 2.53 & 1.82 & 1.59 \\
\addlinespace
\ref{fig:opt} & Muon & $\eta \propto D^{0}$ & $2^{6}$ to $2^{10}$ & $-2$ & $-1$ & 0.323 & 0.006 & 1.83 & 1.50 & 1.46 \\
 & Shampoo & $\eta \propto D^{0}$ & $2^{6}$ to $2^{10}$ & $-2$ & $-1$ & 5.33 & 0.283 & 7.05 & 1.72 & 1.89 \\
 & SOAP & $\eta \propto D^{0}$ & $2^{6}$ to $2^{10}$ & $-2$ & $-1$ & 1.11 & 0.026 & 2.70 & 1.59 & 1.57 \\
 & NorMuon & $\eta \propto D^{-1}$ & $2^{6}$ to $2^{10}$ & $-5$ & $+1$ & 1.17 & 0.003 & 2.68 & 1.52 & 1.46 \\
 & AdamH & $\eta \propto D^{-1/2}$ & $2^{6}$ to $2^{10}$ & $-3$ & $0$ & 0.969 & 0.000 & 2.58 & 1.61 & 1.55 \\
 & MuonH & $\eta \propto D^{-1/2}$ & $2^{6}$ to $2^{10}$ & $-2$ & $-1$ & 0.073 & 0.008 & 1.57 & 1.50 & 1.47 \\
 & RMSprop & $\eta \propto D^{-1}$ & $2^{6}$ to $2^{10}$ & $-6$ & $-1$ & 0.922 & 0.012 & 2.75 & 1.83 & 1.59 \\
 & Lion & $\eta \propto D^{-1}$ & $2^{6}$ to $2^{10}$ & $-5$ & $+1$ & 1.31 & 0.007 & 3.05 & 1.74 & 1.74 \\
 & SF-AdamW & $\eta \propto D^{-1}$ & $2^{6}$ to $2^{10}$ & $-6$ & $-1$ & 1.07 & 0.014 & 2.89 & 1.82 & 1.65 \\
 & ADOPT & $\eta \propto D^{-1}$ & $2^{6}$ to $2^{10}$ & $-5$ & $-1$ & 1.13 & 0.008 & 2.78 & 1.65 & 1.58 \\
 & LAMB & $\eta \propto D^{-1/2}$ & $2^{6}$ to $2^{10}$ & $-1$ & $0$ & 0.976 & 0.000 & 2.55 & 1.57 & 1.58 \\
 & Adafactor & $\eta \propto D^{-1/2}$ & $2^{6}$ to $2^{10}$ & $-1$ & $+1$ & 0.105 & 0.001 & 1.69 & 1.58 & 1.59 \\
\addlinespace
\ref{fig:loops} & Transformer & Depth $L$ & $2$ to $64$ & $-1$ & $0$ & 0.083 & 0.000 & 1.91 & 1.83 & 1.69 \\
 & Looped & Loops $R$ & $1$ to $16$ & $-1$ & $0$ & 0.174 & 0.000 & 2.58 & 2.41 & 2.15 \\
 & Linear Attn. & Context $S$ & $2^{5}$ to $2^{9}$ & $-2$ & $-1$ & 0.032 & 0.003 & 1.94 & 1.92 & 1.82 \\
 & ResNet & Depth $L$ & $2$ to $32$ & $-3$ & $-1$ & 0.202 & 0.064 & 1.50 & 1.35 & 1.20 \\
 & Transformer & Heads $H$ & $4$ to $64$ & $-5$ & $0$ & 0.880 & 0.000 & 2.65 & 1.77 & 1.59 \\
 & Transformer & Head dim. & $2^{3}$ to $2^{8}$ & $-2$ & $0$ & 0.641 & 0.000 & 2.45 & 1.81 & 1.76 \\
 & CNN & Image side & $7$ to $56$ & $-3$ & $0$ & 0.574 & 0.000 & 0.665 & 0.091 & 0.086 \\
 & MLP & Input dim. & $49$ to $3136$ & $-2$ & $0$ & 0.038 & 0.000 & 0.155 & 0.117 & 0.121 \\
 & GRU & Length $S$ & $49$ to $3136$ & $-2$ & $+1$ & 0.665 & 0.074 & 1.74 & 1.49 & 0.339 \\
 & State Space & Length $S$ & $49$ to $3136$ & $-2$ & $-1$ & 0.314 & 0.042 & 2.30 & 1.99 & 1.42 \\
 & Transformer & $\gamma$, depth $L$ & $2$ to $32$ & $-4$ & $0$ & 0.109 & 0.000 & 1.80 & 1.69 & 1.69 \\
 & ResNet & $\gamma$, depth $L$ & $2$ to $32$ & $-5$ & $-1$ & 0.318 & 0.003 & 1.47 & 1.15 & 1.15 \\
\addlinespace
\ref{fig:batch} & Adam & $\eta \propto B^{1/2}$ & $1$ to $16$ & $+2$ & $+1$ & 0.099 & 0.002 & 1.92 & 1.82 & 1.70 \\
 & SGD-M & $\eta \propto B^{2}$ & $1$ to $16$ & $+5$ & $0$ & 0.355 & 0.000 & 2.54 & 2.19 & 1.80 \\
 & Lion & $\eta \propto B$ & $1$ to $16$ & $+5$ & $0$ & 0.478 & 0.000 & 2.65 & 2.17 & 1.78 \\
 & Muon & $\eta \propto B$ & $1$ to $16$ & $+2$ & $0$ & 0.333 & 0.000 & 2.33 & 2.00 & 1.77 \\
 & Lion & $1-\beta_2 \propto B$ & $1$ to $16$ & $+3$ & $0$ & 0.240 & 0.000 & 2.57 & 2.33 & 1.74 \\
 & Muon & $1-\beta \propto B$ & $1$ to $16$ & $+1$ & $0$ & 0.032 & 0.000 & 2.27 & 2.24 & 1.76 \\
 & AdamW & $\lambda \propto B^{1/2}$ & $1$ to $16$ & $+3$ & $0$ & 0.948 & 0.000 & 2.91 & 1.96 & 1.89 \\
\bottomrule
\end{tabular}

\end{table}

\paragraph{Illustration of Maximal Balance (\Cref{fig:principle}).}
The four panels train a small program with Adam under SP, i.e., the unmodified program with initialization variance $1/\text{fan-in}$, and under the rule that AutoP finds from the program's code. We apply the rule from the smallest size shown and average over eight seeds. For width, a ReLU MLP with input dimension $8$, two hidden layers of width $D$, and a scalar output is trained for $8$ steps on a fixed batch. We report the ratio between the root mean squares of $\Delta W h$ and $W_0 h$ at the second hidden layer. For depth, a pre-norm residual MLP with $L$ blocks $x \leftarrow x + \gamma\, W_2\, \phi(W_1\, \mathrm{norm}(x))$ of width $32$ is trained in the same way, and we report the change in the summed branches during training relative to the embedded input. For context length, one layer of linear attention with output $o_t = \kappa \sum_{s \leq t} (v_s k_s^\top)\, q_t$ is trained on sequences of $S$ random tokens, and we report the change of $o_S$ relative to the embedding at the last position. For batch size, the MLP at width $64$ is trained on $8192$ examples of a noisy teacher in batches of $B$, and we report the same ratio as for width on held-out inputs. AutoP gives \mup\ for the MLP, $\gamma \propto L^{-1}$ with $\epsilon \propto L^{-1}$ inside the blocks, $\kappa \propto S^{-1}$, and the SDE rules of Adam.

\section{Longer Runs of Larger Models}
\label{app:exp-details}

The experiments of \Cref{sec:experiments} use short runs of small models. This section scales width, depth, recurrence, context length, and batch size in longer runs of larger models, on OpenWebText \citep{Gokaslan2019OpenWeb} and CIFAR-5M \citep{nakkiran2020deep}. Most of these runs use a TPU v4-32 cluster, while the short runs of \Cref{sec:experiments} and \Cref{app:suite,app:new-rules} use NVIDIA TITAN RTX GPUs. Unless noted otherwise, we train a GPT-2-style transformer \citep{radford2019gpt2} with depth $L = 3$, attention head dimension $d_\mathrm{head} = 64$, MLP expansion ratio $1$, sequence length $S = 128$, and vocabulary size $V = 96$, with learned positional embeddings and without learnable gains in the layer normalizations, biases, or weight decay. The queries and keys are normalized to unit root mean square before the attention logits. We refer to this model as the default transformer in the following. We initialize the readout layer and the output projection of each residual block at $0.01\, D^{-1/2}$, the embeddings with standard deviation $0.1$, and all other layers with $\sigma_\ell = D_{\ell-1}^{-1/2}$. We train with Adam, using $\beta_1 = 0.9$, $\beta_2 = 0.95$, and $\epsilon = 10^{-8}$, a linear warmup over $1000$ steps followed by a linear decay to zero, and a default learning rate $\eta_0 = 10^{-4}$, at a base width $D_\mathrm{base} = 128$ and a base depth $L_\mathrm{base} = 3$. The runs train for $1530$ steps with a batch size of $B = 512$ sequences, i.e., $10^8$ tokens, and evaluate the loss on $10^6$ held-out tokens at $100$ checkpoints. The sweeps compare SP, which fixes the per-layer hyperparameters as the size grows, with AutoP, which multiplies them by $n^{s_\omega}$.

\subsection{Width Scaling Across Architectures (Section~\ref{sec:exp:arch})}
\label{app:exp-arch}
\begin{figure}[tbp]
\centering
\includegraphics[width=0.78\textwidth]{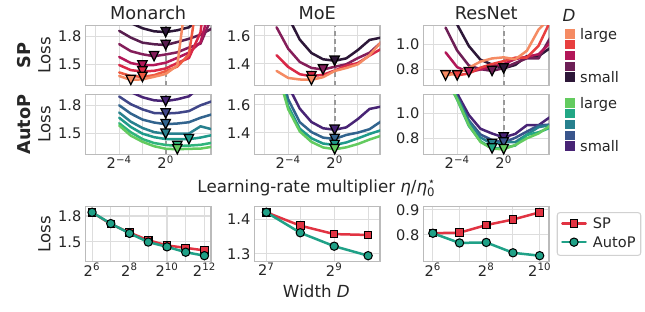}
\caption{\small\textbf{AutoP transfers the learning rate across width in longer runs of three architectures.} We train a Monarch-structured transformer and a mixture-of-experts (MoE) transformer on OpenWebText and a ResNet on CIFAR-5M with Adam, at widths up to $2^{12}$, $2^{10}$, and $2^{10}$. (\textbf{Top}) Under SP, the optimal learning rate shifts as the width grows. (\textbf{Middle}) Under AutoP, the base learning rate stays close to optimal. (\textbf{Bottom}) At the base learning rate, the loss keeps decreasing with width under AutoP, while under SP it decreases more slowly or increases. $\blacktriangledown$ marks the optimum of each curve, and darker curves correspond to smaller widths.}
\label{fig:arch-scale}
\end{figure}

We fix the optimizer to Adam and sweep the width over $D \in \{2^6, \ldots, 2^{12}\}$ for the Monarch transformer, $\{2^7, \ldots, 2^{10}\}$ for the mixture-of-experts transformer, and $\{2^6, \ldots, 2^{10}\}$ for the ResNet. The two transformers train on OpenWebText \citep{Gokaslan2019OpenWeb} with the default configuration, except that the Monarch transformer uses $d_\mathrm{head} = 32$ and a base width of $64$. The Monarch transformer replaces each dense matrix with a Monarch matrix \citep{dao2022monarch}, and the mixture-of-experts transformer replaces each MLP with eight experts and routes each token to the top two. The ResNet is a residual convolutional network trained on CIFAR-5M with a batch size of $B = 128$. The panels sweep the learning rate over logarithmically spaced values around $\eta_0$, with the per-layer learning rate $\eta_\ell = \eta_0$ under SP and $\eta_\ell = \eta_0\, (D / D_\mathrm{base})^{s_{\eta_\ell}}$ under AutoP. Under AutoP, the optimal learning rate stays within a factor of four of the base learning rate and the loss at the base learning rate improves with width for all three architectures (\Cref{fig:arch-scale}). Under SP, the optimum decreases by a factor of $8$ for the Monarch transformer, $4$ for the mixture of experts, and at least $32$ for the ResNet.

\subsection{Width Scaling Across Optimizers (Section~\ref{sec:exp:opt})}
\label{app:exp-opt}
\begin{figure}[tbp]
\centering
\includegraphics[width=\textwidth]{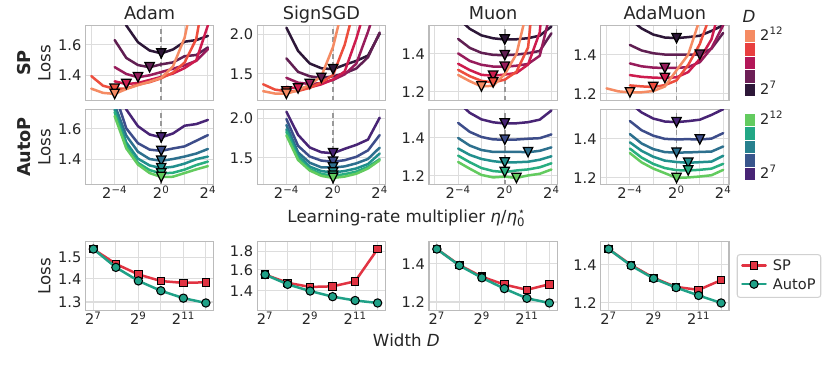}
\caption{\small\textbf{AutoP transfers the learning rate across width in longer runs of four optimizers.} The columns train the default transformer over widths from $D = 2^7$ to $D = 2^{12}$ with Adam, SignSGD, Muon, and AdaMuon. (\textbf{Top}) Under SP, the optimal learning rate shifts as the width grows for all four optimizers. (\textbf{Middle}) Under AutoP, the loss at the base learning rate stays close to the best loss at all widths. (\textbf{Bottom}) At the base learning rate, the loss under AutoP keeps decreasing with width, while under SP it stalls or degrades at larger widths. $\blacktriangledown$ marks the optimum of each curve, and darker curves correspond to smaller widths.}
\label{fig:opt-scale}
\end{figure}

We fix the architecture to the default transformer and sweep $D \in \{2^7, \ldots, 2^{12}\}$ for Adam, SignSGD, Muon, and AdaMuon (\Cref{fig:opt-scale}). The panels sweep the learning rate over $9$ values, with two further lower values under SP for Adam and SignSGD at widths $2^{11}$ and $2^{12}$ and for AdaMuon at width $2^{12}$. Muon and AdaMuon use the $\beta_1$, $\beta_2$, and $\epsilon$ of the default configuration, with $\epsilon$ scaled per layer according to AutoP.

\subsection{Scaling Depth, Recurrence, and Context Length (Section~\ref{sec:exp:loops})}
\label{app:exp-loops}
\paragraph{Depth.} We sweep $L \in \{3, 6, 12, 24, 48, 96, 192\}$ for the default transformer with $D = 128$, with $\gamma = 1$ under SP and $\gamma = L_\mathrm{base}/L$ under AutoP.

\paragraph{Looped Transformer.} A looped transformer applies a stack of $L$ weight-tied blocks $R$ times, with $\gamma$ multiplying each residual branch. Since the same weights act at every recurrence, both the initial branches and their updates add coherently across the $R$ recurrences. Maximal balance at the normalizations of the residual stream then gives $\gamma \propto R^{-1}$ at fixed $L$, and with the CompleteP rule across the $L$ blocks of the stack (\Cref{app:depth}), $\gamma \propto (LR)^{-1}$ when both sizes grow. The concurrent Loop-\mup\ \citep{wang2026loop} derives the same factor $R^{-1}$ and combines it with the depth factor $L^{-1/2}$ of Depth-\mup. We apply a stack of $L = 3$ blocks of the default transformer with $D = 128$ over $R \in \{3, 6, 12, 24, 48\}$ recurrences and train for $5000$ steps with $B = 512$, with $\gamma = 1$ under SP and $\gamma = R_\mathrm{base}/R$ under AutoP.

\paragraph{Linear Attention.} A linear-attention layer accumulates a state $H_t = H_{t-1} + \kappa\, k_t v_t^\top$ over the $S$ positions of a sequence and reads it out as $o_t = H_t^\top q_t$, where $k_t$, $v_t$, and $q_t$ are the key, value, and query at position $t$ and $\kappa$ is an attention multiplier. The outer products $k_t v_t^\top$ share a mean across positions, so the state grows coherently with $S$, and maximal balance at the instruction that receives the readout gives $\kappa \propto S^{-1}$. A linear-attention transformer with $L = 3$, $D = 128$, and $B = 128$ classifies CIFAR-5M images, and we vary the context length $S \in \{32, 64, 96, 128, 256, 384, 512\}$ by changing the resolution of the images. The default attention multiplier is $\kappa_\mathrm{base} = 0.25$ at $S_\mathrm{base} = 32$, and AutoP sets $\kappa = \kappa_\mathrm{base}\, S_\mathrm{base}/S$.

\paragraph{MLP-Mixer.} The token-mixing layer of an MLP-Mixer multiplies the sequence by a matrix $M \in \mathbb{R}^{S \times S}$, so the context length acts as a width for this matrix, and AutoP gives the corresponding \mup\ rules, $\sigma_M \propto S^{-1/2}$ and $\eta_M \propto S^{-1}$ under Adam. An MLP-Mixer with $D = 128$ and $B = 128$ classifies CIFAR-5M images over $S \in \{32, 64, 96, 128, 256, 384, 512, 768\}$ under these rules.

\subsection{Scaling Batch Size (Section~\ref{sec:exp:batch})}
\label{app:exp-batch}
\begin{figure}[tbp]
\centering
\includegraphics[width=\textwidth]{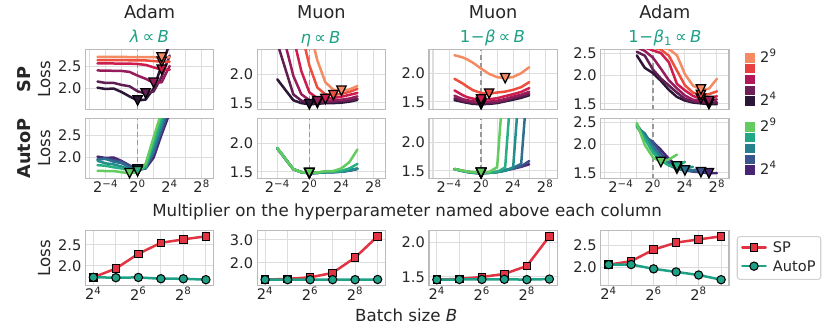}
\caption{\small\textbf{In longer runs at batch sizes from $16$ to $512$, AutoP transfers Adam's weight decay and Muon's learning rate and momentum rate.} The columns sweep the hyperparameter in the rule shown above them on the three-block transformer, at a fixed budget of training tokens. In the first three columns, Adam's weight decay per step $\lambda$ and Muon's learning rate and $1-\beta$ transfer under AutoP, while under SP the optimum shifts and the loss degrades. In the fourth column, the optimum of Adam's momentum does not follow the rule $1-\beta_1 \propto B$. We plot the loss against the multiplier on the value of $1-\beta_1$ at $B = 16$, and the optimum stays at nearly the same $1-\beta_1$ at all batch sizes, so under AutoP it shifts to smaller multipliers. At a multiplier of one, the loss under AutoP still decreases with $B$, while under SP it increases. $\blacktriangledown$ marks the optimum of each curve, and darker curves correspond to smaller batch sizes.}
\label{fig:batch-scale}
\end{figure}

The batch-size experiments with the three-block transformer (\Cref{fig:batch-scale}) train on OpenWebText at a fixed budget of $N = 99{,}876{,}864$ tokens with sequence length $S = 128$ and batch sizes $B \in \{16, 32, 64, 128, 256, 512\}$. The number of optimizer steps $T = N/(BS)$ therefore ranges from $48{,}768$ down to $1{,}524$, and we use the default transformer configuration with $D = 128$ and $L = 3$ and warm up over $2^{21}$ tokens. Under SP, the hyperparameters are fixed at their values at $B = 16$, and under AutoP, we scale them from these values according to the rule found by AutoP. When the scaled value lies between two sweep points, we interpolate the loss linearly in the logarithm of the multiplier.

For Muon, the rule is $\eta \propto B$ and $1-\beta \propto B$ with a decay per step $\lambda \propto B$, and we sweep the learning rate over $10$ values and $1-\beta$ over $11$ values (the second and third columns). For Adam, the rule is $\eta \propto \sqrt{B}$, $\epsilon \propto B^{-1/2}$, $1-\beta_1, 1-\beta_2 \propto B$, and a decay per step $\lambda \propto B$. Adam's hyperparameters at $B = 16$ are $\eta = 10^{-3}$, $1-\beta_1 = 0.003$, and $1-\beta_2 = 0.001$, which the rule maps to $\beta_1 = 0.9$ and $\beta_2 = 0.968$ at $B = 512$, and we average two seeds. We sweep the decay per step over $10$ values around $2^{-13}$ (the first column). Under AutoP, the optimal weight decay stays within a factor of two of the base value, and the loss at the base value stays between $1.72$ and $1.77$ up to $B = 512$. Under SP, the optimal weight decay grows by a factor of $8$ and the best loss increases from $1.77$ to $2.73$.

The rule $1-\beta_1 \propto B$ does not transfer the optimum of Adam's momentum in this setting (the fourth column). The lowest loss occurs at $1-\beta_1$ between $0.19$ and $0.38$ at all batch sizes, where the momentum average spans only a few steps. The optimal multiplier on $1-\beta_1 = 0.003$ therefore changes by only a factor of two under SP, while under AutoP it decreases from $2^7$ at $B = 16$ to $2$ at $B = 512$. At a multiplier of one, the loss under AutoP decreases from $2.05$ to $1.76$ as $B$ grows, while under SP it increases to $2.74$. Adam's learning rate and $1-\beta_2$ have no clear optimum in this setting: at $B = 16$, the loss changes by at most $0.11$ over a factor of $2^7$ in the learning rate and by less than $0.05$ over a factor of $2^6$ in $1-\beta_2$.

\section{Transfer of the Attention Multiplier}
\label{app:attn}

\begin{figure}[!htbp]
\centering
\begin{minipage}[t]{0.48\linewidth}
\centering
\includegraphics[width=\linewidth]{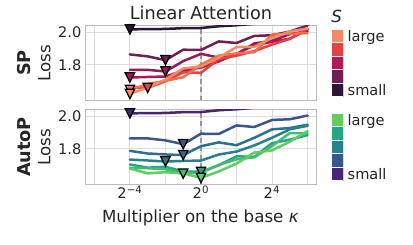}
\caption{\small\textbf{Under AutoP, the optimal attention multiplier of linear attention stays within a factor of four across context length.} We plot the loss against the multiplier $\kappa$, relative to its default value, at the base learning rate, for context lengths $S$ from $32$ to $512$, set by the resolution of the CIFAR-5M images. (\textbf{Top}) Under SP, the optimal $\kappa$ shifts to the smallest value in the sweep as $S$ grows. (\textbf{Bottom}) Under AutoP, which scales $\kappa \propto S^{-1}$, the optimum for $S \geq 64$ stays within a factor of four of the default value. $\blacktriangledown$ marks the optimum of each curve, and darker curves correspond to smaller context lengths.}
\label{fig:attn}
\end{minipage}\hfill
\begin{minipage}[t]{0.48\linewidth}
\centering
\includegraphics[width=\linewidth]{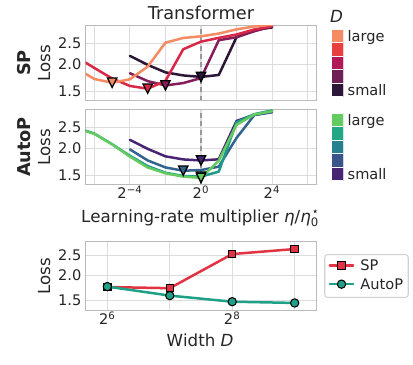}
\caption{\small\textbf{The rules for width, depth, and batch size transfer the learning rate when all three grow at once.} We grow a transformer trained with Adam from $(D, L, B) = (64, 2, 2)$ to $(512, 16, 16)$ at a fixed budget of $64{,}000$ training sequences (two seeds). (\textbf{Top}) Under SP, the optimal learning rate decreases by a factor of $32$. (\textbf{Middle}) Under AutoP, the optimal learning rate stays within a factor of two of the base learning rate. (\textbf{Bottom}) At the base learning rate, the loss under AutoP decreases with every doubling of the sizes, while under SP it increases at the larger sizes. $\blacktriangledown$ marks the optimum of each curve, and darker curves correspond to smaller sizes.}
\label{fig:ladder}
\end{minipage}
\end{figure}

For the linear-attention model of \Cref{app:exp-loops}, AutoP scales the attention multiplier as $\kappa \propto S^{-1}$. \Cref{fig:attn} sweeps $\kappa$ itself at the base learning rate, as a multiple of its default value $\kappa_\mathrm{base}$ at the smallest context length $S = 32$. Under SP, the best $\kappa$ is the smallest value in the sweep for most context lengths, so the optimum lies at or below the lower end of the sweep. Under AutoP, the optimum lies inside the sweep for $S \geq 64$, between one quarter of the default value and the default value, while at $S = 32$ the loss depends on $\kappa$ only weakly. The optimal $\kappa$ therefore decreases with $S$ under SP and stays within a factor of four of the default value under AutoP, consistent with the rule $\kappa \propto S^{-1}$.

\section{Scaling Width, Depth, and Batch Size Together}
\label{app:ladder}

The rules that AutoP finds for different sizes of one program can be applied at once. We write a single training program with three sizes: the width $D$ and depth $L$ of a pre-norm transformer with a multiplier $\gamma$ on its residual branches, and the batch size $B$ of Optax's Adam, which runs for $T = N/B$ steps. We then call AutoP once for each size as in \Cref{app:usage}. For width, AutoP gives \mup, and for depth it gives $\gamma \propto L^{-1}$ with $\epsilon \propto L^{-1}$ in the blocks. For batch size at a fixed number of sequences $N$, it gives $\eta \propto B^{1/2}$, $\epsilon \propto B^{-1/2}$, and $1-\beta_1, 1-\beta_2 \propto B$. Under AutoP, we multiply the hyperparameters of the smallest model by the product of the three rules, while under SP we leave them unchanged.

We train the models of \Cref{fig:ladder} as character-level language models on OpenWebText with sequences of $64$ characters, four attention heads, and a learning rate that decays linearly to zero. The sizes double from one model to the next, so the largest model is eight times wider and deeper than the smallest and uses a batch size eight times larger, with $T = 64{,}000/B$ steps. The moment rates $1-\beta_1$ and $1-\beta_2$ at the smallest batch size are $1/8$ of Optax's defaults, so the rule recovers the defaults at $B = 16$. Under SP, the optimal learning rate decreases by a factor of $32$ from the smallest to the largest model, and the loss at the base learning rate increases from $1.75$ to $2.69$. Under AutoP, the loss at the base learning rate decreases from $1.75$ to $1.46$, below the best loss of $1.64$ that SP reaches on the largest model with a retuned learning rate.

At larger sizes, we grow four transformers from $(D, L, B) = (128, 3, 32)$ to $(1024, 24, 256)$ on OpenWebText at a fixed budget of $2 \times 10^8$ tokens, with $\beta_1$ held fixed across the four models (\Cref{app:exp-batch}). In this run, the optimal learning rate under SP decreases by a factor of at least four, and the loss of the largest model at the base learning rate is $1.31$ under SP and $1.26$ under AutoP.

\end{document}